\documentclass{article}
\usepackage[T1]{fontenc}
\usepackage{microtype,graphicx,booktabs,multirow}
\usepackage{amsmath,amssymb,mathtools}
\usepackage{xcolor,colortbl}
\usepackage[hyperfootnotes=false]{hyperref}

\usepackage[preprint]{icml2027}
\usepackage{algorithm,algorithmic}

\definecolor{navy}{HTML}{1F4E79}
\hypersetup{colorlinks=true,linkcolor=navy,citecolor=navy,urlcolor=navy,pdfborder={0 0 0}}
\newcommand{\ours}{\rowcolor{navy!6}}
\newcommand{\human}{\rowcolor{gray!10}}
\newcommand{\best}[1]{\textbf{#1}}
\newcommand{\abovehuman}[1]{\underline{#1}}
\newcommand{\both}[1]{\underline{\textbf{#1}}}
\newcommand{\temp}{\mathcal{T}}
\newcommand{\mem}{\tilde{M}_t}
\newcommand{\pstop}{p_{\mathrm{stop},t}}
\newcommand{\sscore}{\mathrm{SS}_{25}}
\newcommand{\fref}[1]{Figure~\ref{fig:#1}}
\newcommand{\tref}[1]{Table~\ref{tab:#1}}
\newcommand{\aref}[1]{Appendix~\ref{app:#1}}
\newsavebox{\tablemeasure}
\NewDocumentEnvironment{fitTable}{mm+b}{%
  \setlength{\tabcolsep}{0pt}%
  \sbox{\tablemeasure}{\begin{tabular}{#2}#3\end{tabular}}%
  \setlength{\tabcolsep}{\dimexpr(\linewidth-\wd\tablemeasure-0.2pt)/#1/2\relax}%
  \begin{tabular}{#2}#3\end{tabular}}{}
\icmltitlerunning{ActSight: Viewing as Acting via Interleaved Perception and Action}
\begin{document}
\twocolumn[
\icmltitle{ActSight: Viewing as Acting via Interleaved Perception and Action\texorpdfstring{\\}{ }for Human Gaze Prediction}
\icmlsetsymbol{equal}{*}
\begin{icmlauthorlist}
\icmlauthor{Zixun Gao}{equal,syhc}
\icmlauthor{Yipeng Zhang}{equal,smea}
\icmlauthor{Xiao Zhang}{equal}
\icmlauthor{Daolong Yang}{smea}
\icmlauthor{Shizheng Zhou}{smea}
\icmlauthor{Chengcai Wang}{smea}
\end{icmlauthorlist}
\icmlaffiliation{syhc}{Shen Yuan Honors College, Beihang University, Beijing, China}
\icmlaffiliation{smea}{School of Mechanical Engineering and Automation, Beihang University, Beijing, China}
\icmlcorrespondingauthor{Chengcai Wang}{cc\_wang@buaa.edu.cn}
\icmlkeywords{Visual Attention, Scanpath Prediction, Active Vision, Visual Search, Spatial Working Memory}
\vskip 0.3in
]
\printAffiliationsAndNotice{\icmlEqualContribution}
\raggedbottom
\tolerance=1600
\emergencystretch=1.5em
\clubpenalty=10000
\widowpenalty=10000
\begin{abstract}
Constrained by a narrow fovea, humans do not process a scene in a single glance, but instead sample and integrate evidence across saccades. To model this process, prevailing predictors either decode whole scanpaths jointly or predict fixations autoregressively over static features. In closed-loop rollouts, however, they struggle to balance accuracy with human variability, correct landing deviations, and calibrate long-horizon exploration. To address these limitations, we adopt a \emph{Viewing as Acting} perspective that places visual observations and saccadic actions on equal footing in a closed loop. Building on this view, we propose \textbf{ActSight}, centered on a causal backbone interleaving saccadic actions and foveal observations, paired with two complementary modules: an in-place 2D spatial working memory with soft inhibition of return, and a shared-memory decoder for localization and stopping. Through coordinated temporal and spatial updates, ActSight dynamically revises routes as new foveal evidence arrives; moreover, switching or nullifying a residual intent condition unifies visual search and free viewing without architectural changes. On COCO-Search18 and COCO-FreeView, ActSight outperforms leading baselines in conditional density prediction and sampled closed-loop accuracy while exhibiting human-aligned variability, revisitation, and stopping dynamics.
\end{abstract}

\begin{figure}[t]
\centering
\includegraphics[width=0.92\columnwidth]{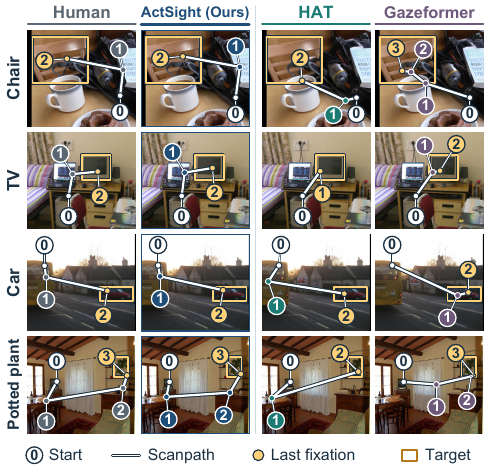}
\caption{\textbf{Scanpath comparison in goal-directed visual search.} Compared with \textbf{HAT} and \textbf{Gazeformer}, \textbf{ActSight} produces more human-like exploration routes and dynamic course correction under distractors, such as inspecting the left laptop before shifting to the target in \emph{TV}. Each model shows the closest of ten $\temp=0.5$ rollouts to the human path under dynamic time warping.}
\label{fig:loop}
\end{figure}

\section{Introduction}
\label{sec:intro}
Predicting how humans allocate visual attention across space and time is central to computer vision and cognitive science, with applications in human--computer interaction, virtual reality, and active perception \citep{mondal2023gazeformer,wang2025adaptive}. Because high-acuity vision is confined to a narrow fovea, humans cannot resolve a natural scene in a single glance; instead, guided by peripheral vision, the eyes sample foveal details across sequential saccades and integrate evidence to plan subsequent gaze \citep{najemnik2005optimal}. This dynamic process manifests as a sequence of fixations known as a \emph{scanpath}. Scanpath modeling spans goal-directed \emph{target-present} (TP) and \emph{target-absent} (TA) search as well as unconstrained \emph{free viewing} (FV).

\begin{figure*}[!t]
\centering
\includegraphics[width=0.71\textwidth]{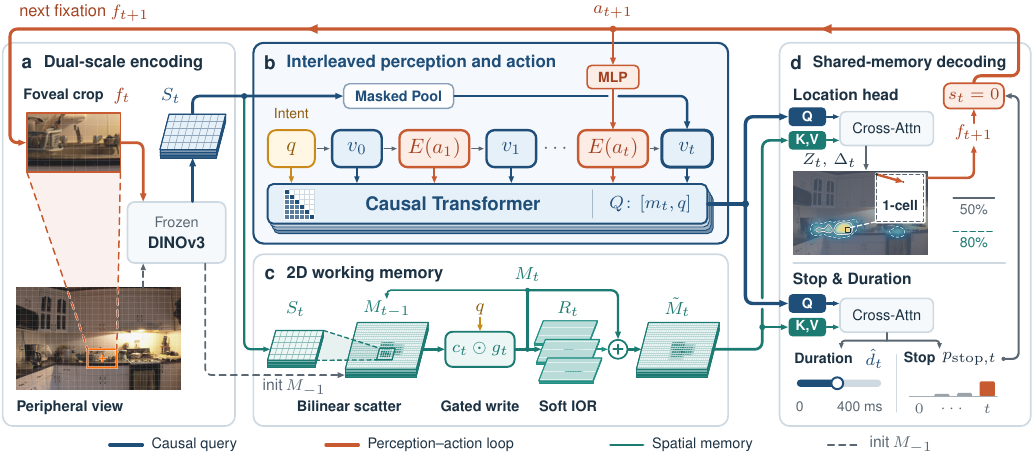}
\caption{\textbf{Overview of the ActSight closed-loop architecture.} \textbf{(a)} A shared visual encoder extracts peripheral features once to initialize spatial memory and encodes a native-resolution foveal crop at each fixation. \textbf{(b)} Foveal tokens alternate with saccadic actions after a residual intent token in a causal Transformer, while \textbf{(c)} gated in-place write-back and soft inhibition of return update the 2D working memory. \textbf{(d)} Cross-attention heads jointly decode the next fixation and stopping probability from spatial memory to close the loop.}
\label{fig:architecture}
\end{figure*}

Prevailing scanpath predictors follow two main paradigms: non-autoregressive models such as Gazeformer \citep{mondal2023gazeformer} and ScanDiff \citep{cartella2025scandiff} decode a whole scanpath from static global features via one-pass regression or iterative denoising, whereas autoregressive models such as HAT \citep{yang2024hat} predict fixations and stopping step by step over precomputed multiscale features. Although effective on human prefixes or average trajectory fitting, both paradigms still exhibit two key limitations in autonomous \emph{closed-loop rollouts}. First, \textbf{accuracy and natural human variability are difficult to reconcile} (\fref{loop}). Because observers explore a scene along multiple plausible routes, inter-observer variability is an intrinsic property of active vision rather than noise. Yet existing models either collapse onto near-deterministic routes that miss this diversity, denoise paths with lower accuracy and distorted early spread, or sample overly diffuse distributions that degrade localization. Second, \textbf{dynamic correction and long-horizon exploration remain miscalibrated}. Whereas humans use new foveal details to correct landing deviations and accumulated evidence to regulate exploration depth and revisitation, existing methods struggle to adjust at actual landing points, causing errors to compound across steps. Over longer horizons, models also abandon search before exhausting candidates and either suppress return fixations or linger repetitively in free exploration.

To address these limitations, we revisit gaze modeling from a \textbf{Viewing as Acting} perspective that places visual observations and saccadic actions on equal footing. As emphasized by active vision and sensorimotor theories, perception operates as a closed loop of action and sensory feedback \citep{aloimonos1988active,bajcsy1988active,oregan2001sensorimotor}; specifically, in human gaze, each saccade alters the next foveal observation, which in turn shapes subsequent actions. This reciprocal coupling motivates our central question: \emph{how can we build a unified closed-loop state from interleaved perception and action to jointly govern localization and stopping?}

To this end, we propose \textbf{ActSight} (\fref{architecture}), centered on a causal backbone with two complementary modules to preserve temporal history and 2D spatial layout. Along the temporal pathway, the \textbf{interleaved perception--action causal backbone} alternates saccadic actions with foveal observations at landing points to track their causal evolution. Along the spatial pathway, the \textbf{in-place 2D spatial working memory} writes foveal features onto the peripheral grid and fuses soft inhibition of return to maintain cross-saccade evidence and exploration state. Bridging both pathways, the \textbf{shared-memory decoder} queries spatial memory with temporal state and intent to drive localization and stopping. Through these complementary updates, ActSight revises trajectories as new foveal evidence arrives while preserving inter-observer variability. Moreover, switching or nullifying a residual intent condition adapts ActSight across visual search and free viewing without architectural changes.

Our main contributions are:
\begin{itemize}\setlength{\itemsep}{1pt}\setlength{\parskip}{0pt}\setlength{\topsep}{2pt}
\item \textbf{``Viewing as Acting'' closed-loop framework.} ActSight treats foveal observations and saccades equally via an interleaved causal backbone, an in-place 2D working memory, and a shared-memory decoder, unified by residual intent.
\item \textbf{Representation, module, and alignment attribution.} By probing frozen encoders, ablating core modules, and shifting foveal crops at inference, we separate policy gains from dense-annotation priors, clarify module roles, and verify action--observation alignment reliance.
\item \textbf{Cross-benchmark fidelity.} On COCO-Search18 and COCO-FreeView, ActSight outperforms leading baselines in conditional density, sampled accuracy, and free-viewing saliency, matching human variability, revisitation, and stopping.
\end{itemize}

\section{Related Work}
\label{sec:related}

\textbf{Human gaze prediction and visual search scanpaths.}
Early visual attention models focused on static spatial saliency \citep{itti1998model}. Probabilistic frameworks later unified evaluation via center priors and information gain \citep{kummerer2015information} and probed representations with fixed readouts \citep{kummerer2017understanding,linardos2021deepgaze}. Static saliency, however, captures spatial distribution without visit order. Subsequent work therefore shifted to dynamic scanpath prediction across free-viewing conditional density in DeepGaze~III \citep{kummerer2022deepgaze3} and TP and TA search on COCO-Search18 \citep{chen2021cocosearch18,yang2022targetabsent}. Early sequential search models paired inverse reinforcement learning with panoptic segmentation to form spatial belief maps \citep{kirillov2019panoptic,yang2020predicting}. Recent end-to-end predictors follow two paradigms: non-autoregressive models such as Gazeformer \citep{mondal2023gazeformer} and diffusion-based ScanDiff \citep{cartella2025scandiff} decode full paths from static global features, whereas autoregressive models such as HAT \citep{yang2024hat} and DeepGaze3.5-VL \citep{agrawal2026deepgaze35vl} predict sequentially over single-pass multiscale or vision--language features. In contrast, rather than decoding paths from static or precomputed features, we model each saccade as an active sampling action that acquires foveal observations in a closed loop.

\textbf{Active vision and closed-loop perception--action modeling.}
Active vision and sensorimotor theories frame perception as a closed loop of action and sensory feedback rather than single-pass image processing \citep{aloimonos1988active,bajcsy1988active,oregan2001sensorimotor}. In sequential sampling, ideal-observer theory casts human search as fixation selection that maximizes information gain \citep{najemnik2005optimal}. Recurrent attention models select local glimpse locations via learned policies \citep{mnih2014recurrent}, and adaptive vision networks pair foveated sampling with evidence-sufficiency stopping \citep{wang2025adaptive}. Meanwhile, action-conditioned sequence models show that jointly encoding explicit actions and observations over frozen self-supervised features captures action-induced state evolution \citep{assran2025vjepa2,zhou2025dinowm}. Ideal-observer models, however, do not scale to complex natural scenes, whereas deep active sampling and action-conditioned models target machine recognition efficiency or general state prediction. In contrast, we model human gaze in natural scenes and interleave saccadic actions with foveal observations on equal causal footing to jointly govern localization and stopping.

\textbf{Spatial working memory, differentiable mapping, and inhibition of return.}
Multi-step closed-loop exploration requires maintaining a spatially aligned scene memory while balancing visited and unvisited regions. For spatial memory, differentiable mapping and forward projection accumulate local observations onto a unified 2D feature grid by geometric coordinates \citep{henriques2018mapnet,niklaus2020softmax,philion2020lift}. Meanwhile, to regulate exploration history, cognitive science identifies inhibition of return (IOR; \citealp{klein2000inhibition}), the tendency to suppress recently visited locations in favor of novel regions. Computational models either apply hard spatial masks at inference to exclude visited neighborhoods \citep{yang2020predicting,yang2024hat} or encode fixation history in continuous representations that permit natural revisitation \citep{kummerer2022deepgaze3,roth2023scandy}. Hard masks, however, overly suppress natural revisitation, whereas existing continuous history representations remain decoupled from dynamic foveal updates. In contrast, we write foveal features in place onto the peripheral grid and fuse soft IOR to track cross-saccade evidence and exploration.

\section{Method}
\label{sec:method}
Human scene viewing is a partially observable, closed-loop active sampling process. We formalize closed-loop scanpath generation (Section~\ref{sec:formulation}), introduce dual-scale observations and residual intent (Section~\ref{sec:dualscale}), detail our causal backbone and two modules (Sections~\ref{sec:backbone}--\ref{sec:decoder}), and describe training and inference (Section~\ref{sec:training}).

\subsection{Problem Formulation}
\label{sec:formulation}
Let $I\in\mathbb R^{H\times W\times 3}$ denote an input image, $\mathcal C$ a target-category set, and $c\in\mathcal C\cup\{\varnothing\}$ a task cue, where $c\in\mathcal C$ specifies the target in TP and TA search and $c=\varnothing$ indicates FV. Following standard protocols, viewing starts at the image center $f_0=(0.5,0.5)$ in normalized coordinates $[0,1]^2$. At step $t\geq 0$, the observer acquires a foveal observation at $f_t=(x_t,y_t)$ and draws a stopping decision $s_t\in\{0,1\}$. If $s_t=0$, gaze shifts to $f_{t+1}\in[0,1]^2$; the rollout ends when $s_t=1$ or $t=T_{\max}$.

For $T\leq T_{\max}$ autonomous steps, let $f_{1:T}=(f_1,\ldots,f_T)$ and $s_{0:T}=(s_0,\ldots,s_T)$ denote the fixation and stopping sequences, with history $H_t=(I,c,f_{0:t})$. Under policy $p_\theta$, the joint probability of any valid scanpath with $s_t=0$ for all $t<T$ factorizes as
\begin{equation}
\label{eq:path}
\begin{aligned}
&p_\theta(f_{1:T},s_{0:T}\mid I,c,f_0)\\
&\quad=\prod_{t=0}^{T}p_\theta(s_t\mid H_t)\prod_{t=0}^{T-1}p_\theta(f_{t+1}\mid H_t,s_t=0).
\end{aligned}
\end{equation}
Here $\pstop=p_\theta(s_t=1\mid H_t)$ models step-wise stopping, while the second product models next-fixation transitions given continued exploration.

To instantiate Eq.~\eqref{eq:path} in a closed loop, \textbf{ActSight} recursively summarizes $H_t$ into complementary states $(m_t,\mem)$ (\fref{architecture}). The \textbf{interleaved perception--action causal backbone} tracks the temporal evolution of actions and foveal observations in $m_t$. Concurrently, the \textbf{in-place 2D spatial working memory} updates aligned foveal evidence and soft IOR across the 2D grid in $\mem$. The \textbf{shared-memory decoder} then queries $\mem$ with $m_t$ and the residual intent to jointly predict stopping and next-fixation transitions.

\subsection{Dual-Scale Visual Observation and Residual Intent}
\label{sec:dualscale}
\begin{algorithm}[t]
\caption{ActSight Closed-Loop Scanpath Inference}
\label{alg:loop}
\begin{algorithmic}[1]
\REQUIRE Image $I$, cue $c\in\mathcal C\cup\{\varnothing\}$, budget $T_{\max}$, decoder ($\temp$ or Mode)
\ENSURE Scanpath $\{f_0,f_1,\ldots,f_T\}$
\STATE Initialize $M_{-1}$ from $I$ and $q$ via Eq.~\eqref{eq:q}; set $u_{-1}=r_{-1}=0$, $f_0=(0.5,0.5)$
\FOR{$t=0,1,\ldots,T_{\max}$}
\STATE Crop native view at $f_t$, encode $S_t$ via $\Phi_{\mathrm{vis}}$, and pool $v_t$
\STATE \textbf{if} $t\geq 1$ \textbf{then} project $a_t=(f_t,f_t-f_{t-1})$ to $E(a_t)$
\STATE Update $m_t$ from $\tau_t$ (Eq.~\ref{eq:seq}) and $\mem$ via Eqs.~\eqref{eq:write}--\eqref{eq:ior}
\STATE Decode $(Z_t,\Delta_t,\pstop)$ and $s_t$ via Eqs.~\eqref{eq:readout}--\eqref{eq:decode}
\STATE \textbf{if} $s_t=1$ \textbf{or} $t=T_{\max}$ \textbf{then break}
\STATE Sample or select $f_{t+1}$ via Eq.~\eqref{eq:decode}
\ENDFOR
\STATE \textbf{return} $\{f_0,\ldots,f_t\}$
\end{algorithmic}
\end{algorithm}
\textbf{Dual-scale visual observation.}
ActSight extracts peripheral and foveal features with a shared visual encoder $\Phi_{\mathrm{vis}}$. Before viewing, $I$ is resized to $640\times 1024$ and encoded by $\Phi_{\mathrm{vis}}$ into a $20\times 32\times d_{\mathrm{vis}}$ peripheral grid; unit-$L_2$ normalization, linear projection to $d=512$, and 2D sinusoidal positional encoding yield $M_{-1}\in\mathbb R^{20\times 32\times d}$. At each step $t\geq 0$, we crop a $160\times 256$ foveal window around $f_t$ from the native-resolution image, at roughly $2.7\times$ the peripheral areal sampling density; encoding with $\Phi_{\mathrm{vis}}$, unit-$L_2$ normalization, and a foveal linear projection yield $S_t\in\mathbb R^{5\times 8\times d}$.

\textbf{Residual intent condition.}
Visual attention combines bottom-up stimulus exploration with top-down task modulation \citep{itti1998model,yang2024hat}. Accordingly, we represent cue $c$ as a residual intent $q\in\mathbb R^d$:
\begin{equation}
\label{eq:q}
q=\begin{cases}
q_{\mathrm{null}}+\Delta q_c, & c\in\mathcal C,\\
q_{\mathrm{null}}, & c=\varnothing.
\end{cases}
\end{equation}
Here $q_{\mathrm{null}}\in\mathbb R^d$ is a task-agnostic exploratory base and $\Delta q_c\in\mathbb R^d$ encodes category-$c$ target modulation, unifying TP, TA, and FV without architectural changes.

\subsection{Interleaved Perception--Action Causal Backbone}
\label{sec:backbone}
We represent saccadic actions and foveal observations as tokens on equal footing in a causal sequence, modeling their reciprocal evolution to produce the temporal state $m_t\in\mathbb R^d$.

\textbf{Observation and action tokens.}
At step $t$, attention pooling over $S_t\in\mathbb R^{5\times 8\times d}$ aggregates foveal features into an observation token $v_t\in\mathbb R^d$. For $t\geq 1$, a two-layer MLP maps the landing coordinates and displacement $a_t=(f_t,\,f_t-f_{t-1})\in\mathbb R^4$ to an action token $E(a_t)\in\mathbb R^d$.

\textbf{Causal interleaved evolution.}
Up to step $t$, $q$ heads an alternating sequence of actions and observations:
\begin{equation}
\label{eq:seq}
\tau_t=\big[q,\;v_0,\;E(a_1),\;v_1,\;\ldots,\;E(a_t),\;v_t\big]\in\mathbb R^{(2t+2)\times d}.
\end{equation}
Each token receives a learnable type embedding for intent, observation, or action, along with a step-$k$ sinusoidal positional encoding shared by $E(a_k)$ and $v_k$. A 4-layer causal Transformer processes $\tau_t$ and takes the output at $v_t$ as $m_t\in\mathbb R^d$ (\aref{implementation}), using causal masking during training to match step-by-step closed-loop inference.

\subsection{In-Place 2D Spatial Working Memory}
\label{sec:memory}
\begin{table*}[!t]
\caption{\textbf{Target-present (TP) search and frozen visual backbone comparison on COCO-Search18.} The bottom four rows vary the frozen encoder under a fixed ActSight policy. R50: ResNet-50; Sem: SemSS; Rec: Recall; Hit: Hit@6 (\%); AUC: TFP-AUC. IRL and DeepGaze3.5-VL run for 6 fixed steps; ActSight's one-step and closed-loop columns use validation-loss and rollout-selected checkpoints (\tref{single}). \textbf{Bold}: best model; \underline{underline}: better than Human LOO; ---: not applicable.}
\label{tab:tp}
\centering\footnotesize
\renewcommand{\arraystretch}{0.90}
\begin{fitTable}{13}{l*{12}{r}}
\toprule
&\multicolumn{3}{c}{$\temp=1.0$}&\multicolumn{4}{c}{$\temp=0.5$}&\multicolumn{3}{c}{Mode}&\multicolumn{2}{c}{One step}\\
\cmidrule(lr){2-4}\cmidrule(lr){5-8}\cmidrule(lr){9-11}\cmidrule(l){12-13}
Model (frozen backbone) & SS$\uparrow$ & FED$\downarrow$ & Rec$\uparrow$ & SS$\uparrow$ & Sem$\uparrow$ & FED$\downarrow$ & Hit$\uparrow$ & SS$\uparrow$ & Sem$\uparrow$ & AUC$\uparrow$ & cIG$\uparrow$ & cAUC$\uparrow$\\
\midrule
\human Human LOO & 0.509 & 1.327 & 0.717 & 0.509 & 0.483 & 1.327 & 87.33 & 0.509 & 0.483 & 4.538 & --- & ---\\
\midrule
IRL (R50 / PanopticFPN) & 0.181 & 4.968 & 0.003 & 0.177 & 0.179 & 4.980 & 84.05 & 0.175 & 0.173 & \abovehuman{4.739} & $-$0.988 & 0.8195\\
DeepGaze3.5-VL & 0.205 & 4.819 & 0.013 & 0.207 & 0.218 & 4.799 & \both{96.16} & 0.204 & 0.213 & 4.158 & 2.577 & \best{0.9493}\\
Gazeformer (R50 / Mask R-CNN) & 0.451 & 1.546 & 0.182 & 0.451 & 0.424 & 1.546 & \abovehuman{89.71} & 0.451 & 0.424 & \both{4.982} & --- & ---\\
HAT (R50 / Mask2Former) & 0.371 & 2.127 & 0.616 & 0.477 & 0.449 & 1.418 & 78.76 & \abovehuman{0.547} & \abovehuman{0.491} & \abovehuman{4.830} & 2.497 & 0.9473\\
ScanDiff (DINOv2 / CLIP) & 0.399 & 1.789 & 0.550 & 0.435 & 0.387 & 1.479 & 74.92 & 0.442 & 0.396 & 4.196 & --- & ---\\
\midrule
ActSight (R50 / ImageNet) & 0.447 & 1.593 & 0.613 & 0.492 & 0.454 & 1.376 & 74.51 & \abovehuman{0.512} & 0.468 & 4.423 & 2.418 & 0.9385\\
ActSight (R50 / Mask2Former) & 0.468 & 1.486 & 0.634 & \abovehuman{0.513} & 0.469 & \abovehuman{1.289} & 80.34 & \abovehuman{0.536} & \abovehuman{0.494} & \abovehuman{4.792} & 2.497 & 0.9416\\
ActSight (R50 / Mask R-CNN) & 0.487 & 1.423 & \best{0.654} & \both{0.532} & \both{0.485} & \abovehuman{1.232} & 83.48 & \abovehuman{0.546} & \both{0.504} & \abovehuman{4.954} & 2.701 & 0.9482\\
\ours ActSight (DINOv3) & \best{0.491} & \best{1.378} & 0.645 & \abovehuman{0.531} & \abovehuman{0.484} & \both{1.211} & 83.07 & \both{0.559} & \abovehuman{0.495} & \abovehuman{4.966} & \best{2.725} & 0.9491\\
\bottomrule
\end{fitTable}
\end{table*}
Alongside the temporal backbone, we maintain an image-aligned spatial working memory $M_t\in\mathbb R^{20\times 32\times d}$ on the peripheral grid. Each step applies in-place write-back and soft IOR to form the readout memory $\mem\in\mathbb R^{20\times 32\times d}$.

\textbf{Bilinear in-place write-back.}
At step $t$, using $f_t$ and the native image dimensions, bilinear splatting (\aref{implementation}) projects $S_t$ onto the peripheral grid to yield aligned features $\tilde S_t\in\mathbb R^{20\times 32\times d}$ and coverage $c_t\in[0,1]^{20\times 32}$. Residual intent $q$ modulates the gate $g_t=\sigma(\mathrm{Linear}([M_{t-1};\,\tilde S_t;\,q]))$ for the in-place update:
\begin{equation}
\label{eq:write}
M_t=M_{t-1}+c_t\odot g_t\odot(\tilde S_t-M_{t-1}).
\end{equation}

\textbf{Soft IOR and memory readout.}
We also maintain a three-channel exploration state $R_t=[u_t;\,r_t;\,\rho_t]\in\mathbb R^{20\times 32\times 3}$ on the peripheral grid to record cumulative coverage $u_t$, visit recency $r_t$, and target semantic similarity $\rho_t$. Adding a linear projection of $R_t$ yields $\mem$:
\begin{equation}
\label{eq:ior}
\begin{aligned}
u_t&=\min\{1,u_{t-1}+c_t\},\; r_t=\min\{1,\gamma r_{t-1}+c_t\},\\
\rho_t&=\mathbb I[c\in\mathcal C]\cos(M_t,q),\; \mem=M_t+\mathrm{Linear}(R_t),
\end{aligned}
\end{equation}
where $u_{-1}=r_{-1}=0$ and $\gamma=0.7$ controls recency decay.

\subsection{Shared-Memory Decoder}
\label{sec:decoder}
\textbf{Dual-branch memory readout.}
Separate linear layers map $[m_t;\,q]$ to queries $q_t^{\mathrm{loc}},q_t^{\mathrm{stop}}\in\mathbb R^d$, and 8-head cross-attention $\mathrm{MHCA}(\cdot,\mem)$ reads out $\mem$ for localization and stopping. Modulating $\mem$ cell-wise with $h_t^{\mathrm{loc}}$ yields grid logits $Z_t\in\mathbb R^{20\times 32}$ and sub-cell offsets $\Delta_t\in[0,1]^{20\times 32\times 2}$, while the stopping branch predicts stopping probability $\pstop\in(0,1)$ and auxiliary fixation duration $\hat d_t>0$ from $h_t^{\mathrm{stop}}$:
\begin{equation}
\label{eq:readout}
\begin{aligned}
h_t^{\mathrm{loc}}&=\mathrm{LN}\!\big(q_t^{\mathrm{loc}}+\mathrm{MHCA}(q_t^{\mathrm{loc}},\mem)\big),\\
(Z_t,\Delta_t)&=\Psi_{\mathrm{loc}}\!\big(\mathrm{LN}(\mem)\odot h_t^{\mathrm{loc}}\big),\\
(\pstop,\hat d_t)&=\Psi_{\mathrm{stop}}(h_t^{\mathrm{stop}}),\; h_t^{\mathrm{stop}}=\mathrm{MHCA}(q_t^{\mathrm{stop}},\mem),
\end{aligned}
\end{equation}
where $\Psi_{\mathrm{loc}}$ and $\Psi_{\mathrm{stop}}$ are parallel linear heads.

\textbf{Closed-loop decoding rules.}
At step $t$, we first draw $s_t\sim\mathrm{Bern}(\pstop)$. If $s_t=0$ and $t<T_{\max}$, we sample a cell $(i_{t+1},j_{t+1})$ from $\mathrm{softmax}(Z_t/\temp)$ at temperature $\temp>0$ and add its sub-cell offset $(\Delta_{t,x},\Delta_{t,y})=\Delta_t(i_{t+1},j_{t+1})$:
\begin{equation}
\label{eq:decode}
f_{t+1}=\big((j_{t+1}+\Delta_{t,x})/32,\;(i_{t+1}+\Delta_{t,y})/20\big).
\end{equation}
Deterministic \emph{Mode} decoding instead uses threshold $s_t=\mathbb I[\pstop\geq 0.5]$ and greedy cell selection $(i_{t+1},j_{t+1})=\arg\max_{i,j}Z_t(i,j)$.

\subsection{Training and Closed-Loop Inference}
\label{sec:training}
\textbf{Multi-task training objective.}
During training, $\Phi_{\mathrm{vis}}$ remains frozen and we jointly optimize four losses over human scanpath prefixes:
\begin{equation}
\label{eq:loss}
\mathcal L=\mathcal L_{\mathrm{grid}}+\mathcal L_{\mathrm{off}}+\mathcal L_{\mathrm{stop}}+\lambda_{\mathrm{dur}}\mathcal L_{\mathrm{dur}}.
\end{equation}
Here $\mathcal L_{\mathrm{grid}}$ is a spatial cross-entropy loss over Gaussian-smoothed soft targets, $\mathcal L_{\mathrm{off}}$ is a Smooth-$L_1$ offset loss at the ground-truth cell, $\mathcal L_{\mathrm{stop}}$ is a positive-weighted binary cross-entropy stopping loss, and $\mathcal L_{\mathrm{dur}}$ is an auxiliary Smooth-$L_1$ duration loss for $t\geq 1$ with $\lambda_{\mathrm{dur}}=0.5$ (\aref{implementation}). For TA and FV trajectories reaching $T_{\max}$ without stopping, we omit $\mathcal L_{\mathrm{stop}}$ at the final step.

\textbf{Closed-loop inference.}
At test time, given $(I,c)$, ActSight generates scanpaths autonomously (Algorithm~\ref{alg:loop}).

\section{Experiments}
\label{sec:experiments}
\begin{figure*}[!t]
\centering
\includegraphics[width=0.58\textwidth]{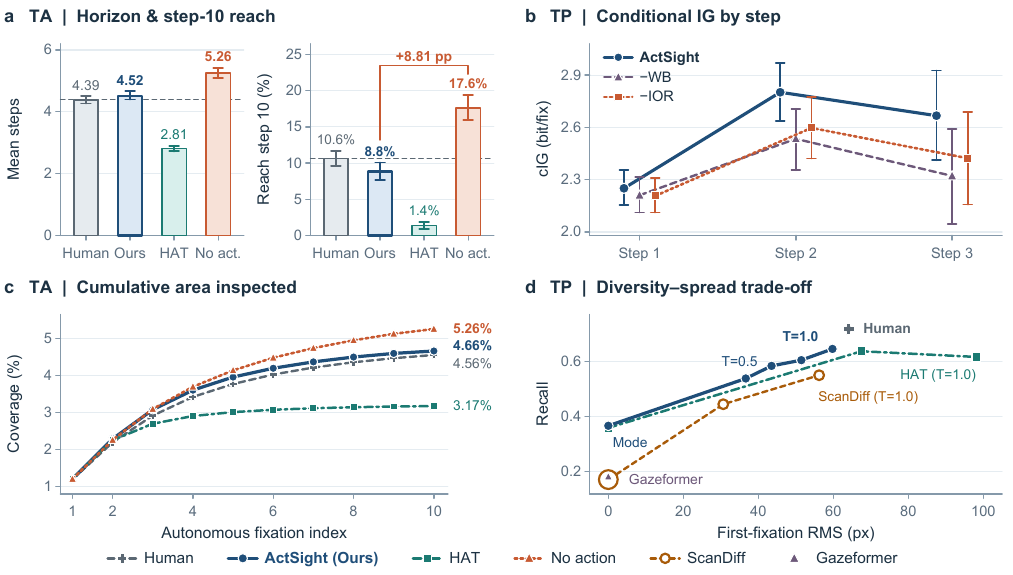}
\caption{\textbf{Search duration, conditional information gain, coverage, and diversity.} \textbf{(a)} TA mean steps and step-10 reach at $\temp=0.5$; \emph{No act.} omits action tokens. \textbf{(b)} Step-wise TP cIG on human prefixes; $-$WB and $-$IOR omit write-back and soft IOR. \textbf{(c)} TA coverage at $\temp=0.5$. \textbf{(d)} TP Recall versus first-fixation RMS. Bars show 95\% CIs (\tref{ci}).}
\label{fig:diagnostics}
\end{figure*}

\begin{table*}[!t]
\caption{\textbf{Target-absent (TA) search on COCO-Search18 with $T_{\max}=10$.} Behavioral columns use $\temp=0.5$; directed columns follow \tref{tp}, with \textbf{bold} marking the closest behavioral match to Human LOO.}
\label{tab:ta}
\centering\footnotesize
\renewcommand{\arraystretch}{0.90}
\begin{fitTable}{12}{l*{11}{r}}
\toprule
&\multicolumn{2}{c}{$\temp=1.0$}&\multicolumn{6}{c}{$\temp=0.5$}&\multicolumn{1}{c}{Mode}&\multicolumn{2}{c}{One step}\\
\cmidrule(lr){2-3}\cmidrule(lr){4-9}\cmidrule(lr){10-10}\cmidrule(l){11-12}
Model & SS$\uparrow$ & Sem$\uparrow$ & SS$\uparrow$ & Sem$\uparrow$ & Steps & Reach \% & Area \% & Revisit \% & SS$\uparrow$ & cIG$\uparrow$ & cNSS$\uparrow$\\
\midrule
\human Human LOO & 0.243 & 0.329 & 0.243 & 0.329 & 4.39 & 10.64 & 4.56 & 19.28 & 0.243 & --- & ---\\
\midrule
HAT-TA & 0.184 & 0.283 & 0.220 & 0.306 & 2.81 & 1.37 & 3.17 & 9.85 & \both{0.256} & 1.663 & 2.899\\
ScanDiff-TA & 0.205 & 0.300 & 0.210 & 0.301 & 2.22 & 0.00 & 2.30 & 30.83 & 0.209 & --- & ---\\
\ours ActSight (Ours) & \best{0.217} & \best{0.313} & \best{0.227} & \best{0.320} & \best{4.52} & \best{8.84} & \best{4.66} & \best{19.15} & 0.236 & \best{1.736} & \best{2.935}\\
\bottomrule
\end{fitTable}
\end{table*}

\subsection{Experimental Setup and Evaluation Protocols}
\label{sec:setup}
\textbf{Benchmarks and metrics.}
We evaluate TP and TA search on COCO-Search18 Split-1 test sets \citep{chen2021cocosearch18,yang2022targetabsent} and FV on the COCO-FreeView validation set \citep{yang2024hat}, with budgets $T_{\max}$ of 6, 10, and 20 (\tref{splits}). Following \citet{kummerer2015information}, \citet{yang2024hat}, and \citet{cartella2025scandiff}, we report one-step conditional information gain (cIG) in bit/fix, cNSS, and cAUC on human prefixes. For closed-loop evaluation, we generate 10 rollouts at $\temp\in\{1.0,0.5\}$ plus Mode decoding, reporting Sequence Score (SS; \citealp{cristino2010scanmatch}), Semantic Sequence Score (SemSS), Fixation Edit Distance (FED), Recall, diversity-aware SS (DSS), and root-mean-square (RMS) first-fixation dispersion. We also report Hit@6 and TFP-AUC on TP, area coverage and revisit rate on TA and FV, and human leave-one-out agreement (Human LOO), detailed in \aref{implementation}. Validation loss and rollout score select one-step and closed-loop checkpoints (\aref{single}).

\subsection{Target-Present Search and Visual Backbones}
\label{sec:tp}
\textbf{Closed-loop accuracy and variability.}
\tref{tp} compares ActSight on TP against IRL \citep{yang2020predicting}, Gazeformer \citep{mondal2023gazeformer}, HAT \citep{yang2024hat}, ScanDiff \citep{cartella2025scandiff}, and DeepGaze3.5-VL \citep{agrawal2026deepgaze35vl}. At $\temp=1.0$, ActSight reaches 0.491 SS, 1.378 FED, 0.645 Recall, and 59.8~px RMS, closest to the 64.1~px human spread (\fref{diagnostics}d). ScanDiff also approaches human spread at 56.2~px RMS, yet static-feature denoising without foveal updates yields 0.399 SS, 1.789 FED, 0.550 Recall, and 0.3540 vs.\ 0.4313 DSS (\aref{cases}), reaching 0.435 SS at $\temp=0.5$ and 0.442 in Mode. HAT over-disperses to 98.1~px RMS, 0.371 SS, and 2.127 FED, whereas Gazeformer hits 89.71\% Hit@6 at $\temp=0.5$ on near-deterministic paths with 0.0~px RMS, 0.451 SS, and 0.182 Recall. At $\temp=0.5$ and Mode, ActSight climbs to 0.531 and 0.559 SS, exceeding 0.509 Human LOO as Recall falls to 0.538 and 0.367 (\fref{diagnostics}d), trading multi-observer coverage for single-route agreement. Fixed 6-step DeepGaze3.5-VL leads Hit@6 at 96.16\% and cAUC at 0.9493 without autonomous stopping yet scores 0.207 SS and 4.799 FED, while Gazeformer leads Mode TFP-AUC at 4.982 vs.\ 4.966. One loss-selected ActSight checkpoint attains 2.725 cIG, 0.507 $\temp=0.5$ SS, and 0.567 Mode SS, all above HAT (\aref{single}).

\begin{table*}[!t]
\caption{\textbf{Free-viewing (FV) evaluation on COCO-FreeView across 603 images with $T_{\max}=20$.} Behavior uses $\temp=1.0$; ScanDiff-FV is retrained on our split (\aref{implementation}), TA transfer uses $q=q_{\mathrm{null}}$, and Human LOO cIG appears in \aref{statistics}. Conventions follow \tref{ta}.}
\label{tab:fv}
\centering\footnotesize
\renewcommand{\arraystretch}{0.90}
\begin{fitTable}{10}{ll*{8}{r}}
\toprule
&&One step&\multicolumn{3}{c}{$\sscore\uparrow$}&\multicolumn{4}{c}{Behavior at $\temp=1.0$}\\
\cmidrule(lr){3-3}\cmidrule(lr){4-6}\cmidrule(l){7-10}
Policy & Training & cIG$\uparrow$ & 1.0 & 0.5 & Mode & RMS (px) & Steps & Area (\%) & Revisit (\%)\\
\midrule
\human Human LOO & --- & $-$2.404 & 0.273 & 0.273 & 0.273 & 64.4 & 14.40 & 11.26 & 42.68\\
\midrule
HAT-FV & FV & \abovehuman{1.447} & 0.202 & 0.243 & \both{0.284} & 92.9 & 11.16 & 12.49 & 1.35\\
ScanDiff-FV & FV & --- & 0.219 & 0.207 & 0.180 & 28.8 & 14.81 & 9.04 & 59.67\\
ActSight (TA transfer) & TA only & \abovehuman{0.644} & 0.089 & 0.096 & 0.115 & 74.4 & 3.38 & 3.74 & 10.94\\
\ours ActSight-FV (Ours) & FV from scratch & \both{1.680} & \best{0.256} & \best{0.262} & 0.253 & \best{60.2} & \best{14.64} & \best{11.90} & \best{38.71}\\
\bottomrule
\end{fitTable}
\end{table*}

\begin{figure*}[!t]
\centering
\includegraphics[width=0.58\textwidth]{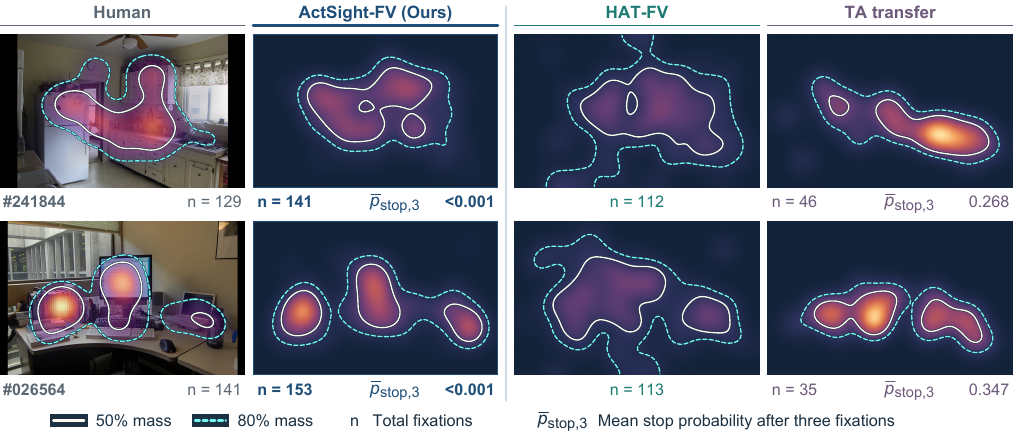}
\caption{\textbf{Closed-loop cumulative fixation density in free viewing.} Unlike early-stopping \textbf{TA transfer} and over-dispersed \textbf{HAT-FV}, \textbf{ActSight-FV} matches human density across sustained exploration. Maps pool ten $\temp=1.0$ center-removed rollouts smoothed with $\sigma=24$~px, reporting $\bar p_{\mathrm{stop},3}$ over surviving paths (\fref{medoids}).}
\label{fig:fv}
\end{figure*}

\textbf{Controlled visual backbones.}
We fix the policy across four frozen visual encoders in the bottom block of \tref{tp}: ResNet-50 \citep{he2016deep} pretrained on ImageNet, Mask2Former \citep{cheng2022masked}, and Mask R-CNN \citep{he2017mask}, and self-supervised DINOv3 \citep{simeoni2025dinov3}. R50 / Mask2Former reaches 0.468 and 0.513 sampled SS with 80.34\% Hit@6, above HAT's 0.371, 0.477, and 78.76\%; R50 / Mask R-CNN attains 0.487, 0.532, and 0.546 SS, 0.654 Recall, and 2.701 cIG, above Gazeformer's 0.451 SS and 0.182 Recall. Without COCO labels, R50 / ImageNet reaches 0.447 and 0.492 sampled SS, beating HAT, while DINOv3 leads cIG at 2.725, $\temp=1.0$ SS at 0.491, and Mode SS at 0.559, matching Mask R-CNN at $\temp=0.5$ with 0.531 vs.\ 0.532. Because image-level classification favors spatially invariant global semantics, using dense representations with spatial localization and object-level discriminability substantially improves closed-loop search. Among dense encoders, unlike closed-set detection or segmentation supervision, label-free DINOv3 retains both rich global scene context and fine object discriminability, yielding the best overall performance. Intuitively, this aligns with human search in natural scenes \citep{najemnik2005optimal,chen2021cocosearch18}: observers use peripheral scene layout and object co-occurrence to narrow candidates, then rely on foveal detail to distinguish targets from similar distractors (\fref{loop}).

\textbf{Inference cost.}
On an RTX 4090, 42.32M-parameter ResNet-50 ActSight runs in 52.57~ms per image in Mode and DINOv3 ActSight in 162.89~ms, versus 57.29~ms for HAT, 50.18~ms for Gazeformer, and 4,523.94~ms for ScanDiff, or 2,327.29~ms cached. Disabling early stopping across all 6 steps raises latency to 115.66~ms versus 97.90~ms for single-pass HAT due to per-step foveal encoding (\aref{cost}).

\subsection{Target-Absent Search and Free Viewing}
\label{sec:longhorizon}
Without a target or target cue, termination relies solely on accumulated exploration history across TA and FV.

\textbf{Target-absent search.}
On TA (\tref{ta}), ActSight leads cIG at 1.736, cNSS at 2.935, and sampled SS and SemSS across both temperatures, matching humans at $\temp=0.5$ in steps, 4.52 vs.\ 4.39, step-10 reach, 8.84\% vs.\ 10.64\%, area coverage, 4.66\% vs.\ 4.56\% (\fref{diagnostics}c), and revisits, 19.15\% vs.\ 19.28\%. Under sampling, HAT-TA stops early at 2.81 steps with 1.37\% reach, 3.17\% coverage, and 9.85\% revisits, while ScanDiff-TA drops from 3.53 to 2.22 steps at $\temp=0.5$ with 0.00\% reach, 30.83\% revisits, and 3.743 Mode FED. In Mode decoding, however, HAT-TA reaches 0.256 SS and 3.874 FED vs.\ 0.236 and 4.922 for ActSight. This gap may stem from aligning one path against heterogeneous TA observers with 0.243 Human LOO SS, favoring short conservative routes: HAT-TA averages 3.00 Mode steps, ending within 2 steps on 62.4\% of trials under a 16~px hard mask, whereas ActSight takes 4.92 steps with 15.85\% reach and 24.18\% revisits under soft IOR, incurring more unmatched steps.

\begin{table*}[!t]
\caption{\textbf{Cross-horizon component ablations on TA and TP search.} Behavioral columns and Hit@6 use $\temp=0.5$; directed columns follow \tref{tp}, with TA human references in \tref{ta}.}
\label{tab:ablation}
\centering\footnotesize
\renewcommand{\arraystretch}{0.90}
\begin{fitTable}{13}{l*{12}{r}}
\toprule
&\multicolumn{7}{c}{Target-Absent (TA, $T_{\max}=10$)}&\multicolumn{5}{c}{Target-Present (TP, $T_{\max}=6$)}\\
\cmidrule(lr){2-8}\cmidrule(l){9-13}
Variant & SS (1.0)$\uparrow$ & SS (0.5)$\uparrow$ & Steps & Reach \% & Revisit \% & Mode$\uparrow$ & cIG$\uparrow$ & SS (1.0)$\uparrow$ & SS (0.5)$\uparrow$ & Hit@6$\uparrow$ & Mode$\uparrow$ & cIG$\uparrow$\\
\midrule
No action tokens & 0.215 & 0.224 & 5.26 & 17.65 & 22.46 & 0.231 & 1.717 & 0.486 & \abovehuman{0.526} & 82.29 & \abovehuman{0.555} & 2.706\\
No write-back & 0.213 & 0.221 & 4.51 & 7.29 & 20.69 & 0.225 & 1.712 & 0.488 & \abovehuman{0.530} & 82.40 & \abovehuman{0.558} & 2.707\\
No soft IOR & 0.213 & 0.225 & 4.61 & 9.64 & 19.21 & 0.228 & 1.661 & 0.472 & \abovehuman{0.515} & 79.75 & \abovehuman{0.536} & 2.650\\
\ours ActSight (Full) & \best{0.217} & \best{0.227} & 4.52 & 8.84 & 19.15 & \best{0.236} & \best{1.736} & \best{0.491} & \both{0.531} & \best{83.07} & \both{0.559} & \best{2.725}\\
\bottomrule
\end{fitTable}
\end{table*}

\begin{figure*}[!t]
\centering
\includegraphics[width=0.58\textwidth]{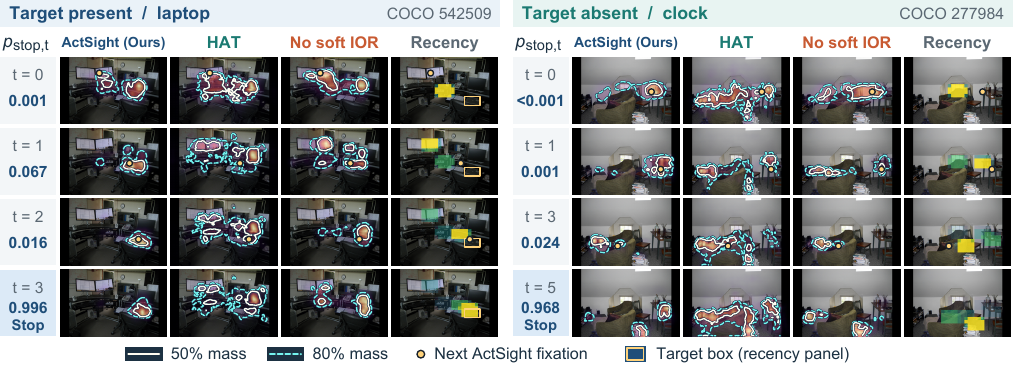}
\caption{\textbf{Step-wise conditional spatial distributions and stopping probability $\pstop$.} On shared ActSight $\temp=0.5$ prefixes, \textbf{ActSight} suppresses visited regions via recency and raises $\pstop$ upon verification or exhaustion. Terminal rows condition on continuing (\fref{cases}).}
\label{fig:search}
\end{figure*}

\textbf{Free viewing and soft-versus-hard IOR.}
Setting $q=q_{\mathrm{null}}$ on COCO-FreeView (\tref{fv}), TA transfer without FV supervision retains 0.644 cIG, yet search stopping priors end rollouts at 3.38 steps (\fref{fv}, \fref{explore}). Trained from scratch without architectural changes, ActSight-FV attains 1.680 cIG, 0.256 and 0.262 sampled SS, and $\temp=1.0$ saliency of 0.849 AUC-Judd, 1.637 NSS, and 0.812 CC, matching humans in steps, 14.64 vs.\ 14.40, RMS, 60.2 vs.\ 64.4~px, coverage, 11.90\% vs.\ 11.26\%, and revisits, 38.71\% vs.\ 42.68\%. ScanDiff-FV matches length at 14.81 steps but narrows landings to 28.8~px RMS, inflating revisits to 59.67\% and lowering coverage to 9.04\%, SS across regimes, and saliency to 0.823 AUC-Judd, 1.244 NSS, and 0.679 CC. Against HAT-FV, ActSight-FV leads cIG at 1.680 vs.\ 1.447, sampled SS by $+0.054$ and $+0.019$, and saliency over 0.839, 1.378, and 0.725: HAT-FV's 24~px hard mask drops revisits to 1.35\%, or 0.00\% under a 24~px radius (\aref{statistics}), and widens RMS to 92.9~px. Conversely, Mode reverses the ranking to 0.284 vs.\ 0.253 SS. This reversal may stem from greedy peak selection without sampling noise: decaying soft IOR leaves dominant saliency peaks nonzero, so ActSight-FV lingers locally as revisits rise from 38.71\% to 62.03\% and coverage falls from 11.90\% to 8.77\%, whereas HAT-FV's 24~px hard mask forces jumps across secondary peaks to sustain 11.30\% coverage.

\subsection{Ablation Studies and Extended Analyses}
\label{sec:ablations}
\textbf{Component ablations.}
Ablating each saccade-triggered update (\tref{ablation}, \tref{ci}) lowers directed scores on TA and TP and reveals complementary roles. \textbf{Action tokens} calibrate long-horizon duration: dropping $E(a_t)$ lifts TA $\temp=0.5$ steps from 4.52 to 5.26 and doubles step-10 reach from 8.84\% to 17.65\% (\fref{diagnostics}a), with mild TP shifts. \textbf{In-place 2D write-back} curbs multi-step revisits: disabling it barely alters overall TP rollouts despite lower step 2--3 cIG (\fref{diagnostics}b), yet raises TA revisits at $\temp=0.5$ by $+1.54$~pp to 20.69\% and yields the sharpest TA SS drops to 0.221 and 0.225 in Mode. \textbf{Soft IOR} dominates spatial calibration and TP search: removing it drops TP Hit@6 to 79.75\% and cIG to 2.650 (\fref{diagnostics}b), alongside the steepest cIG drops to 1.661 on TA and 1.662 on FV.

\textbf{Foveal observation misalignment.}
Further, to test reliance on action--observation alignment beyond initial peripheral features and action history, for $t\geq 1$ we anchor action tokens, write-back, and soft IOR at $f_t$ while shifting only the foveal crop by $0.25$--$1.00$ windows or to a disjoint region (\aref{misalignment}, \fref{fm_mech}, \fref{fm_closed}, \fref{fm_qual}). In one-step prediction, cIG drops monotonically with shift magnitude, losing $0.060$, $0.074$, and $0.071$~bit/fix under a full shift on TP, TA, and FV as TP stopping probability at human endpoints falls $5.21$~pp; in closed-loop rollouts, full shifts lower $\temp=1.0$ SS across tasks, TA reach by $1.60$~pp, and FV revisits by $0.90$~pp. Notably, TP at $\temp=0.5$ decouples target approach from stopping confirmation: peripheral context keeps Hit@6 nearly flat at $83.15\%$ vs.\ $82.78\%$, yet displaced foveal views raise post-hit extra saccades from $5.86\%$ to $16.23\%$, a $+10.37$~pp rise. This indicates that peripheral context suffices for coarse target approach, whereas accurate termination relies directly on aligned foveal observations.

\textbf{White-box evolution.}
On shared prefixes (\fref{search}), recency suppresses inspected desk regions on TP \emph{laptop}, keeping $\pstop\leq 0.067$ for $t\leq 2$ until foveating the target at $t=3$ lifts $\pstop$ to 0.996. On TA \emph{clock}, ruling out candidates raises $\pstop$ from at most 0.024 to 0.968, while HAT forecasts remain broader and removing soft IOR leaves mass on visited regions. Swapping the Transformer for a matched Mamba-1 backbone \citep{gu2024mamba} gives nearly identical TP results, 2.727 vs.\ 2.725 cIG, 83.22\% vs.\ 83.07\% Hit@6, 0.526 vs.\ 0.531 $\temp=0.5$ SS, and 0.556 vs.\ 0.559 Mode SS (\tref{scaling}, \aref{cases}), indicating gains arise from interleaved state modeling rather than a specific operator.

\section{Conclusion and Future Work}
\label{sec:conclusion}
From a \emph{Viewing as Acting} perspective, we presented \textbf{ActSight}, which pairs an interleaved perception--action causal backbone with an in-place 2D spatial working memory with soft IOR and a shared-memory decoder, unified across TP, TA, and FV by residual intent. On COCO-Search18 and COCO-FreeView, ActSight outperforms leading baselines in conditional density and sampled closed-loop accuracy, and matches human variability, revisits, and stopping. Moreover, controlled ablations and foveal observation misalignment clarify the complementary roles of temporal and spatial updates and confirm that closed-loop exploration and stopping rely on action--observation alignment.

Two limitations remain: on TA and FV, loss-selected and rollout-selected checkpoints diverge (\tref{single}), likely from distribution shift between human prefixes and autonomous rollouts; in Mode, decaying soft IOR can linger locally and sequential cropping adds full-budget latency (\aref{cost}). Overall, closed-loop perception--action interleaving provides a unified, intervenable framework for studying \mbox{human active vision.}

\clearpage
\section*{Acknowledgements}
This work was supported by the National Natural Science Foundation of China under Grant 52405003.

\section*{Impact Statement}
This paper advances foundational machine learning research on computational modeling of human visual attention. All experiments use public, anonymized eye-tracking benchmarks without personally identifiable information. Potential applications include visual interface evaluation and foveated rendering. Any practical deployment that collects personal gaze data should follow standard privacy and informed-consent protocols, and we foresee no specific negative societal impacts that warrant special attention here.

\section*{AI Disclosure Statement}
Large language models were used to assist with implementing model and experimental code, developing data analysis and visualization scripts, and refining manuscript text. All AI-assisted code, figures, and text were tested and verified by the authors, who remain fully responsible for the entire content of the paper.

\bibliographystyle{icml2027}
\begingroup
\raggedright
\bibliography{references}
\endgroup
\newpage
\onecolumn
\appendix
\makeatletter\setlength{\@fptop}{0pt}\makeatother
\section{Dataset Splits, Evaluation Details, and Implementation}
\label{app:implementation}

\subsection{Dataset Splits and Evaluation Metrics}
Visual search uses the official image--category Split-1 partitions of COCO-Search18, while free viewing (FV) reserves an internal validation split for checkpoint selection (\tref{splits}). A single image may correspond to multiple search tasks; among the 6,118 human TP test trajectories, 6,005 contain at least one scored spatial transition. In closed-loop evaluation, each policy generates 10 trajectories per task or image at each sampling temperature, for 6,120 TP, 6,120 TA, and 6,030 FV rollouts.

\begin{table}[!ht]
\caption{\textbf{Images, tasks, and human scanpaths across benchmark splits.} Each search task pairs an image with a target category; checkpoint selection covers both validation loss and closed-loop validation performance.}
\label{tab:splits}
\centering\footnotesize
\begin{fitTable}{5}{llrrr}
\toprule
Split & Purpose & Images & Tasks & Human scanpaths\\
\midrule
TP train & Full supervision & 1,934 & 2,163 & 21,622\\
TP validation & Model selection & 315 & 326 & 3,258\\
TP test & Test evaluation & 586 & 612 & 6,118\\
\midrule
TA train & Full supervision & 1,797 & 2,163 & 21,627\\
TA validation & Model selection & 309 & 326 & 3,259\\
TA test & Test evaluation & 542 & 612 & 6,120\\
\midrule
FV train & Training from scratch & 3,343 & --- & 33,343\\
FV internal validation & Model selection & 371 & --- & 3,695\\
FV official validation & Test evaluation & 603 & --- & 6,010\\
\bottomrule
\end{fitTable}
\end{table}

\textbf{ScanDiff evaluation and retraining protocol.}
ScanDiff's released TP and TA task lists match COCO-Search18 Split-1 exactly, so we directly evaluate its released 16-slot search checkpoint on both splits. Because 421 and 95 of our 603 FV evaluation images appear in ScanDiff's published training and validation splits, leaving only 87 common test images, we train a 21-slot ScanDiff-FV policy from scratch on the 3,343 training images in \tref{splits} using AdamW with batch size 128, learning rate $10^{-4}$, and weight decay $10^{-2}$ for 120 epochs, selecting epoch 96 by fixed-noise validation loss on the 371 internal validation images. Both policies use frozen DINOv2 ViT-B/14 features \citep{oquab2024dinov2} with registers and CLIP ViT-B/32 text features. Following the original decoding rule, we retain the contiguous valid prefix, remove the initial center slot while prepending $(256,160)$ only for center-retained scoring, and cap autonomous steps at $T_{\max}$. Across 1,000 DDPM reverse steps, both the initial latent and per-step sampling noise are scaled by $\temp$, and deterministic Mode decoding sets noise to zero.

\textbf{Evaluation protocol and conditional information gain.}
Conditional on continued viewing, ActSight applies a spatial softmax to the $20\times 32$ logits $Z_t$ at $\temp=1$, bilinearly interpolates probabilities to the cell centers of an $80\times 128$ evaluation grid, and normalizes the map to unit mass. For valid human transition $i$ landing in cell $j_i$, with model forecast $P_i$ and task-specific training-set center prior $P_0$, conditional information gain \citep{kummerer2015information} is defined as
\begin{equation}
\label{eq:cig}
\mathrm{cIG}=\frac{1}{N}\sum_{i=1}^{N}\log_2\frac{P_i(j_i)+\varepsilon}{P_0(j_i)+\varepsilon}\quad[\mathrm{bit/fix}],
\end{equation}
with $\varepsilon=10^{-12}$ across 11,384 TP, 26,851 TA, and 86,564 FV transitions. cNSS and cAUC measure standardized response and rank at the realized fixation. Autonomous rollouts are evaluated on a $512\times 320$ width-by-height pixel canvas after stripping the initial center $f_0$. Specifically, SS aligns sequences of 25-pixel spatial cluster IDs \citep{cristino2010scanmatch}, SemSS aligns 133 panoptic segmentation categories, and FED counts sequence edit operations. A human reference path is counted as recalled if its SS with at least one generated rollout exceeds $0.5$, while RMS measures root-mean-square dispersion of first autonomous fixations within a task. On TP, Hit@6 records the fraction of rollouts entering the target box within 6 steps, and TFP-AUC sums cumulative target fixation probabilities over the first 6 steps. On TA and FV, area coverage equals the union area of 25-pixel-radius disks centered at autonomous fixations, and revisit rate equals the fraction of subsequent fixations within 25 pixels of any earlier fixation.

\subsection{Architecture, Normalized Bilinear Splatting, and Optimization}
\textbf{Dual-scale spatial features and cropping.}
Original COCO scene stimuli \citep{lin2014microsoft} have resolution $1050\times 1680$. We resize to $640\times 1024$ for peripheral encoding and crop $160\times 256$ native-resolution foveal patches around $f_t$. Out-of-bounds pixels are padded with ImageNet mean RGB, and $\mathcal V_t\in[0,1]^{5\times 8}$ records each local cell's in-bounds pixel fraction, masking cells with $\mathcal V_t(p)=0$ during attention pooling in Section~\ref{sec:backbone}. DINOv3 ViT-L/16 outputs 1,024-dimensional patch tokens; after discarding class and register tokens, $2\times 2$ average pooling yields stride-32 $20\times 32$ peripheral and $5\times 8$ local spatial grids. ResNet-50 probes discard detection heads and pixel decoders to extract 2,048-dimensional stride-32 final convolutional features, which adjusts only input projection widths and keeps the downstream policy unchanged.

\textbf{Normalized bilinear splatting.}
In Eq.~\eqref{eq:write} of Section~\ref{sec:memory}, splatting maps each cell center $p$ of the local $5\times 8$ grid into continuous coordinates on the $20\times 32$ peripheral grid and assigns validity-weighted bilinear weights $w_{pj}=\mathcal V_t(p)\,w_{pj}^{\mathrm{bilin}}$ to its four neighboring peripheral cells $j$. Summing $b_t(j)=\sum_p w_{pj}$ yields the aligned write-back features $\tilde S_t(j)$ and coverage weights $c_t(j)$:
\begin{equation}
\label{eq:scatter}
\tilde S_t(j)=\begin{cases}
\dfrac{\sum_p w_{pj}S_t(p)}{b_t(j)+\varepsilon}, & b_t(j)>0,\\[6pt]
0, & b_t(j)=0,
\end{cases}
\qquad c_t(j)=\min\{1,\,b_t(j)\},
\end{equation}
where $\varepsilon=10^{-6}$. Soft IOR recency decays with $\gamma=0.7$; during FV rollouts the target similarity channel $\rho_t$ is identically zero while the write gate continues to receive $q_{\mathrm{null}}$.

\textbf{Temporal backbone and optimization hyperparameters.}
The default causal Transformer uses 4 pre-norm layers with 8 heads, hidden width $d=512$, feed-forward width $2{,}048$, and dropout $0.1$; Mamba-1 matches depth and width. In Eq.~\eqref{eq:loss}, losses are averaged over valid non-padded steps: $\mathcal L_{\mathrm{grid}}$ uses Gaussian-smoothed soft targets with $\sigma=0.75$ grid cells, $\mathcal L_{\mathrm{off}}$ and $\mathcal L_{\mathrm{dur}}$ use Smooth-$L_1$ loss with $\beta=0.1$, excluding $t=0$ for $\mathcal L_{\mathrm{dur}}$, and $\mathcal L_{\mathrm{stop}}$ uses positive-weighted binary cross-entropy with positive weight $3.0$. All models train with AdamW, cosine-annealing the learning rate from $10^{-4}$ to $10^{-6}$ with weight decay $10^{-2}$ and gradient norm clip $1.0$, for 35--65 epochs with early stopping and a frozen visual encoder.

\textbf{Checkpoint selection criteria.}
Validation loss is evaluated every epoch and closed-loop validation behavior every 5 epochs: TP closed-loop selection uses the mean of center-retained sampled SS and $\mathrm{TFP\text{-}AUC}/6$, whereas TA and FV use center-removed sampled SS. Validation-loss minima occur at epochs 3--10 and closed-loop optima at epochs 15, 25, or 45; for the primary TP, TA, and FV models, loss-selected and rollout-selected checkpoints lie at epochs 4/25, 6/25, and 6/25, respectively. A single rollout-selected checkpoint is shared across all closed-loop decoding temperatures for each model.

\section{Single Fixed Checkpoint Across Evaluation Protocols}
\label{app:single}
\tref{single} evaluates a single fixed checkpoint simultaneously across one-step conditional density and closed-loop generation protocols. On TP, the epoch-4 validation-loss checkpoint simultaneously attains 2.725~bit/fix cIG, 0.507 SS at $\temp=0.5$, and 0.567 Mode SS, all above HAT. Switching to the rollout-selected checkpoint improves sampled trajectory agreement and lowers one-step cIG, a trade-off that grows more pronounced over long-horizon TA and FV rollouts.

\begin{table}[!ht]
\caption{\textbf{Single fixed checkpoint evaluated across both protocols.} Each row uses one fixed set of weights for all columns, with its selected epoch listed in parentheses. Temperature $\temp=0.35$ was evaluated only for loss-selected search checkpoints. Within each task, \textbf{bold} marks the best comparable score and \underline{underlining} references task-specific Human LOO from Tables~\ref{tab:tp}--\ref{tab:fv}.}
\label{tab:single}
\centering\footnotesize
\begin{fitTable}{9}{llrrrrrrr}
\toprule
&&\multicolumn{4}{c}{Closed-loop $\sscore\uparrow$}&\multicolumn{3}{c}{One step}\\
\cmidrule(lr){3-6}\cmidrule(l){7-9}
Task & Policy and selection (epoch) & 1.0 & 0.5 & 0.35 & Mode & cIG$\uparrow$ & cNSS$\uparrow$ & cAUC$\uparrow$\\
\midrule
\ours TP & ActSight, val.\ loss (4) & 0.444 & 0.507 & \abovehuman{0.524} & \both{0.567} & \best{2.725} & 4.730 & \best{0.9491}\\
\ours TP & ActSight, rollout (25) & \best{0.491} & \both{0.531} & --- & \abovehuman{0.559} & 2.421 & 4.387 & 0.9400\\
TP & HAT & 0.371 & 0.477 & --- & \abovehuman{0.547} & 2.497 & \best{4.767} & 0.9473\\
\midrule
\ours TA & ActSight, val.\ loss (6) & 0.194 & 0.218 & 0.223 & 0.203 & \best{1.736} & \best{2.935} & \best{0.9129}\\
\ours TA & ActSight, rollout (25) & \best{0.217} & \best{0.227} & --- & 0.236 & 0.474 & 1.986 & 0.8762\\
TA & HAT-TA & 0.184 & 0.220 & --- & \both{0.256} & 1.663 & 2.899 & 0.9115\\
\midrule
\ours FV & ActSight-FV, val.\ loss (6) & 0.243 & 0.232 & --- & 0.145 & \both{1.680} & \best{3.381} & 0.9237\\
\ours FV & ActSight-FV, rollout (25) & \best{0.256} & \best{0.262} & --- & 0.253 & \abovehuman{0.408} & 2.301 & 0.8888\\
FV & HAT-FV & 0.202 & 0.243 & --- & \both{0.284} & \abovehuman{1.447} & 3.250 & \best{0.9278}\\
\bottomrule
\end{fitTable}
\end{table}

\section{Computational Cost and Inference Latency}
\label{app:cost}
We profile TP inference from image loading through path decoding on a single NVIDIA GeForce RTX 4090 GPU, using 10 warm-up images and 100 timed images (Tables~\ref{tab:params} and~\ref{tab:stages}). Mode latency scales with realized stopping steps, averaging 1.00, 2.31, and 2.38 decision calls per image for ResNet-50 ActSight, DINOv3 ActSight, and HAT, whereas the full-budget column disables early termination. By contrast, Gazeformer and ScanDiff execute fixed full-path passes in both columns. Specifically, ScanDiff runs the 27.67M-parameter denoiser within its 37.13M trainable parameters across 1,000 sequential denoising steps for 6,418.96~GMAC in total: without cross-attention caching, one stochastic path takes 4,592.59~ms with 4,628.79~ms P95 and ten draws sharing image and text encoding take 18,282.82~ms with 18,316.01~ms P95, whereas caching cross-attention keys, values, and step embeddings per image lowers Mode, single-draw, and ten-draw latency to 2,327.29, 2,356.72, and 2,359.50~ms, respectively.

\begin{table}[!ht]
\caption{\textbf{TP inference parameters, computation, and latency.} Parameters are in millions (M), computation in GMAC, reported per denoising step for ScanDiff, and latency in ms/image; P95 denotes 95th-percentile Mode latency. \textbf{Bold} marks the smallest comparable values.}
\label{tab:params}
\centering\footnotesize
\begin{fitTable}{9}{lrrrrrrrr}
\toprule
&\multicolumn{3}{c}{Parameters (M)}&\multicolumn{2}{c}{GMAC}&\multicolumn{3}{c}{Latency (ms)}\\
\cmidrule(lr){2-4}\cmidrule(lr){5-6}\cmidrule(l){7-9}
Model & Frozen & Trainable & Total & Initial & Per step & Mode & P95 & Full budget\\
\midrule
Gazeformer (R50) & \best{23.45} & 27.75 & 51.20 & 53.38 & 11.86 & \best{50.18} & \best{53.46} & \best{48.54}\\
HAT (R50) & \best{23.45} & 19.33 & 42.78 & \best{37.35} & \best{0.99--1.02} & 57.29 & 76.12 & 97.90\\
ScanDiff & 149.75 & 37.13 & 186.88 & 155.10 & 6.42 & 4,523.94 & 4,565.10 & 4,532.83\\
\ours ActSight (R50) & 23.51 & 18.81 & \best{42.32} & 54.05 & 4.58--4.74 & 52.57 & 54.51 & 115.66\\
\ours ActSight (DINOv3) & 303.08 & \best{17.75} & 320.83 & 1,100.33 & 52.52--52.67 & 162.89 & 199.94 & 266.41\\
\bottomrule
\end{fitTable}
\end{table}

\begin{table}[!ht]
\caption{\textbf{Stage-wise computation and latency breakdown under Mode decoding.} Per-image means reflect repeated step calls; the bottom two blocks list primary stages.}
\label{tab:stages}
\centering\footnotesize
\begin{fitTable}{5}{llrrr}
\toprule
Model & Stage & GMAC/call & ms/call & ms/image\\
\midrule
ActSight (DINOv3) & Read and preprocess & 0.000 & 7.69 & 7.69\\
ActSight (DINOv3) & Peripheral encoding & 1,099.999 & 104.14 & 104.14\\
ActSight (DINOv3) & Initialize $M_{-1}$ & 0.336 & 0.42 & 0.42\\
ActSight (DINOv3) & Native crop encoding & 51.292 & 15.92 & 36.77\\
ActSight (DINOv3) & Sequence, memory, and readout & 1.226--1.379 & 5.61 & 12.96\\
ActSight (DINOv3) & Decode location and stop & 0.000 & 0.44 & 1.03\\
\midrule
ActSight (R50) & Peripheral encoding & 53.383 & 29.66 & 29.66\\
ActSight (R50) & Native crop encoding & 3.336 & 4.66 & 4.66\\
ActSight (R50) & Sequence, memory, and readout & 1.247--1.399 & 5.49 & 5.49\\
\midrule
HAT (R50) & Backbone and pixel decoder & 37.345 & 23.52 & 23.52\\
HAT (R50) & Transformer decoder & 0.991--1.019 & 10.96 & 26.09\\
\bottomrule
\end{fitTable}
\end{table}

Across both visual backbones, ActSight's core policy update requires $\sim$5.5~ms per step; encoding one DINOv3 foveal crop costs only 51.292~GMAC compared with 1,099.999~GMAC for the full peripheral image, so one-time peripheral encoding remains the primary latency component.

\section{Statistical Uncertainty and Diagnostic Analyses}
\label{app:statistics}
\textbf{Paired image-cluster bootstrap.}
Across the 586 TP, 542 TA, and 603 FV images, we draw 10,000 image-cluster bootstrap replicates with replacement and sample all tasks and rollouts of each selected image jointly for both comparators to compute percentile 95\% confidence intervals (\tref{ci}). Differences are defined as comparator minus ActSight before rounding, with rate differences in percentage points (pp).

\begin{table}[!ht]
\caption{\textbf{Paired image-cluster 95\% bootstrap confidence intervals.} Differences equal comparator minus ActSight before rounding; SS excludes $f_0$, TA rates pool eligible events at $\temp=0.5$, and FV revisit rates average image-level fractions, with rate differences in pp.}
\label{tab:ci}
\centering\footnotesize
\begin{fitTable}{6}{llrrrr}
\toprule
Metric & Comparator & ActSight & Comparator value & Difference & 95\% CI\\
\midrule
TP SS, $\temp=1.0$ & ScanDiff & 0.4910 & 0.3990 & $-0.0920$ & $[-0.1033,-0.0808]$\\
TP SS, $\temp=0.5$ & ScanDiff & 0.5309 & 0.4348 & $-0.0961$ & $[-0.1094,-0.0831]$\\
TA SS, $\temp=0.5$ & ScanDiff & 0.2273 & 0.2104 & $-0.0169$ & $[-0.0236,-0.0100]$\\
TA steps, $\temp=0.5$ & ScanDiff & 4.52 & 2.22 & $-2.30$ & $[-2.43,-2.18]$\\
TA revisit rate (\%), $\temp=0.5$ & ScanDiff & 19.15 & 30.83 & $+11.68$ & $[+9.48,+13.82]$\\
FV SS, $\temp=1.0$ & ScanDiff & 0.2564 & 0.2195 & $-0.0369$ & $[-0.0405,-0.0333]$\\
FV revisit rate (\%), $\temp=1.0$ & ScanDiff & 38.71 & 59.67 & $+20.95$ & $[+19.92,+21.98]$\\
TA reach step 10 (\%) & No action tokens & 8.84 & 17.65 & $+8.81$ & $[+7.18,+10.45]$\\
TA revisit rate (\%) & No write-back & 19.15 & 20.69 & $+1.54$ & $[+0.06,+2.98]$\\
TA revisit rate (\%) & No soft IOR & 19.15 & 19.21 & $+0.06$ & $[-1.31,+1.43]$\\
\midrule
FV SS, $\temp=1.0$ & HAT-FV & 0.2564 & 0.2025 & $-0.0539$ & $[-0.0571,-0.0507]$\\
FV SS, $\temp=0.5$ & HAT-FV & 0.2622 & 0.2431 & $-0.0191$ & $[-0.0227,-0.0156]$\\
FV SS, Mode & HAT-FV & 0.2532 & 0.2845 & $+0.0312$ & $[+0.0248,+0.0375]$\\
\bottomrule
\end{fitTable}
\end{table}

\textbf{Trajectory length and budget-truncation breakdown.}
Across the 612 TA tasks, mean absolute error between predicted and human task-mean lengths is 1.213 steps for ActSight versus 1.629 for HAT-TA. Among TA trajectories reaching step 10 at $\temp=0.5$, full ActSight produces 541 paths, comprising 265 voluntary stops at step 10 and 276 budget-truncated paths for a 4.51\% truncation rate; removing action tokens increases this to 1,080 paths, with 713 voluntary stops and 367 budget-truncated paths, raising the truncation rate by $+1.49$~pp to 6.00\%, with 95\% CI $[+0.45,+2.55]$. On FV, removing soft IOR likewise lowers one-step cIG from 1.680 to 1.662~bit/fix.

\textbf{Revisit radius sensitivity and FV Human LOO cIG.}
Increasing the FV revisit threshold from 24 to 25 pixels shifts HAT-FV, which enforces a 24-pixel hard exclusion mask, from 0.00\% to 1.35\%, whereas ActSight-FV shifts smoothly from 37.87\% to 38.71\%. To estimate FV Human LOO cIG in \tref{fv}, same-step fixations from remaining observers are smoothed with a $\sigma=48$~px Gaussian kernel and fall back to the training center prior across the 701 transitions without a peer fixation at that step. Sparse late-step peer observations can assign low density to held-out fixations and thus produce a negative human cIG reference.

\textbf{Released ScanDiff-FV checkpoint comparison.}
On the 87 FV evaluation images that belong to ScanDiff's published test partition, directly evaluating its released 16-slot weights capped at 15 autonomous fixations yields 0.2504 SS at $\temp=1.0$ versus 0.2644 for ActSight-FV, for a paired difference of $-0.0140$, with 95\% CI $[-0.0226,-0.0053]$.

\section{Extended Results and Qualitative Examples}
\label{app:cases}

\subsection{Sequence Backbone Swap, Extended TP Metrics, and Trajectory Outcomes}
\tref{scaling} compares the default 4-layer causal Transformer against a matched Mamba-1 backbone on COCO-Search18 TP. Retaining the initial center fixation $f_0$ systematically elevates SS and Recall across all policies (\tref{details}). \tref{outcomes} partitions all 6,120 TP and 6,120 TA rollouts of full ActSight at $\temp=0.5$ into mutually exclusive behavioral outcomes. On FV, fine-tuning from TA-initialized weights instead of training from scratch yields 0.258 SS at $\temp=1.0$ and cumulative saliency scores of 0.848 AUC-Judd, 1.644 NSS, and 0.813 CC, consistent with the from-scratch primary model. Moreover, under ScanDiff's diversity-aware sequence score (DSS; Eq.~8 of \citealp{cartella2025scandiff}) computed with center-removed SS on TP at $\temp=1.0$, ActSight attains a task-mean DSS of 0.4313, exceeding 0.3540 for ScanDiff, 0.3177 for Gazeformer, and 0.3173 for HAT, and approaching the 0.5094 Human LOO reference; ScanDiff's within-model SS is 0.5116 versus 0.5094 across human observers.

\begin{table}[!ht]
\caption{\textbf{Sequence backbone swap on COCO-Search18 TP.} FED and Hit@6 (\%) use $\temp=0.5$; conventions follow \tref{tp}.}
\label{tab:scaling}
\centering\footnotesize
\begin{fitTable}{7}{l*{6}{r}}
\toprule
&\multicolumn{1}{c}{1.0}&\multicolumn{3}{c}{$\temp=0.5$}&\multicolumn{1}{c}{Mode}&\\
\cmidrule(lr){2-2}\cmidrule(lr){3-5}\cmidrule(lr){6-6}
Sequence backbone & SS$\uparrow$ & SS$\uparrow$ & FED$\downarrow$ & Hit$\uparrow$ & SS$\uparrow$ & cIG$\uparrow$\\
\midrule
Mamba-1 & 0.481 & \abovehuman{0.526} & \abovehuman{1.287} & \best{83.22} & \abovehuman{0.556} & \best{2.727}\\
\ours ActSight (Transf.) & \best{0.491} & \both{0.531} & \both{1.211} & 83.07 & \both{0.559} & 2.725\\
\bottomrule
\end{fitTable}
\end{table}

\begin{table}[!ht]
\caption{\textbf{Extended TP evaluation at $\temp=0.5$.} Within each metric pair, \emph{Out} removes $f_0$ and \emph{In} retains $f_0$; AUC denotes TFP-AUC, Hit denotes Hit@6 (\%), and Fix denotes mean autonomous steps. \textbf{Bold} marks the best score and \underline{underlining} marks values better than Human LOO under the matching scoring convention.}
\label{tab:details}
\centering\footnotesize
\begin{fitTable}{11}{l*{10}{r}}
\toprule
&\multicolumn{2}{c}{SS$\uparrow$}&\multicolumn{2}{c}{SemSS$\uparrow$}&&&&\multicolumn{2}{c}{Recall$\uparrow$}&\\
\cmidrule(lr){2-3}\cmidrule(lr){4-5}\cmidrule(lr){9-10}
Policy & Out & In & Out & In & FED$\downarrow$ & AUC$\uparrow$ & Hit$\uparrow$ & Out & In & Fix\\
\midrule
ScanDiff & 0.435 & 0.605 & 0.387 & 0.578 & 1.479 & 4.174 & 74.92 & 0.445 & 0.797 & 2.02\\
No action tokens & \abovehuman{0.526} & \abovehuman{0.675} & 0.478 & \abovehuman{0.649} & \abovehuman{1.224} & \abovehuman{4.695} & 82.29 & \best{0.563} & 0.824 & 1.48\\
No write-back & \abovehuman{0.530} & \abovehuman{0.677} & \both{0.484} & \both{0.653} & \abovehuman{1.218} & \abovehuman{4.710} & 82.40 & 0.547 & 0.822 & 1.46\\
No soft IOR & \abovehuman{0.515} & \abovehuman{0.666} & 0.471 & 0.644 & \abovehuman{1.258} & 4.536 & 79.75 & 0.546 & 0.823 & 1.50\\
Mamba-1 & \abovehuman{0.526} & \abovehuman{0.672} & 0.481 & \abovehuman{0.648} & \abovehuman{1.287} & \abovehuman{4.701} & \best{83.22} & 0.552 & \best{0.828} & 1.57\\
\ours ActSight (Full) & \both{0.531} & \both{0.678} & \both{0.484} & \both{0.653} & \both{1.211} & \both{4.754} & 83.07 & 0.538 & 0.827 & 1.46\\
\bottomrule
\end{fitTable}
\end{table}

\begin{table}[!ht]
\caption{\textbf{Mutually exclusive trajectory outcomes for full ActSight at $\temp=0.5$.} Covers 6,120 TP and 6,120 TA rollouts; the final column lists representative COCO image IDs and target cues.}
\label{tab:outcomes}
\centering\footnotesize
\begin{fitTable}{6}{lrrlrl}
\toprule
Trajectory outcome & Count & Share & Conditional share & Median steps & Example ID (cue)\\
\midrule
TP hit, no extra saccade & 4,790 & 78.27\% & 94.22\% (of hits) & 1 & ---\\
TP miss, voluntary stop & 1,031 & 16.85\% & 99.52\% (of misses) & 2 & 134715 (sink)\\
TP miss, truncated & 5 & 0.08\% & 0.48\% (of misses) & 6 & 021452 (chair)\\
TP hit, extra saccade & 294 & 4.80\% & 5.78\% (of hits) & 2 & 486383 (TV)\\
\midrule
TA stop before step 10 & 5,579 & 91.16\% & 91.16\% (of all TA) & 4 & 527578 (microwave)\\
TA stop at step 10 & 265 & 4.33\% & 48.98\% (of step-10 paths) & 10 & 519649 (sink)\\
TA truncated at step 10 & 276 & 4.51\% & 51.02\% (of step-10 paths) & 10 & 039477 (chair)\\
\bottomrule
\end{fitTable}
\end{table}

\clearpage
\subsection{Full Step-by-Step Search Cases and Free-Viewing Density Maps}
\begin{figure}[!ht]
\centering
\includegraphics[width=\linewidth]{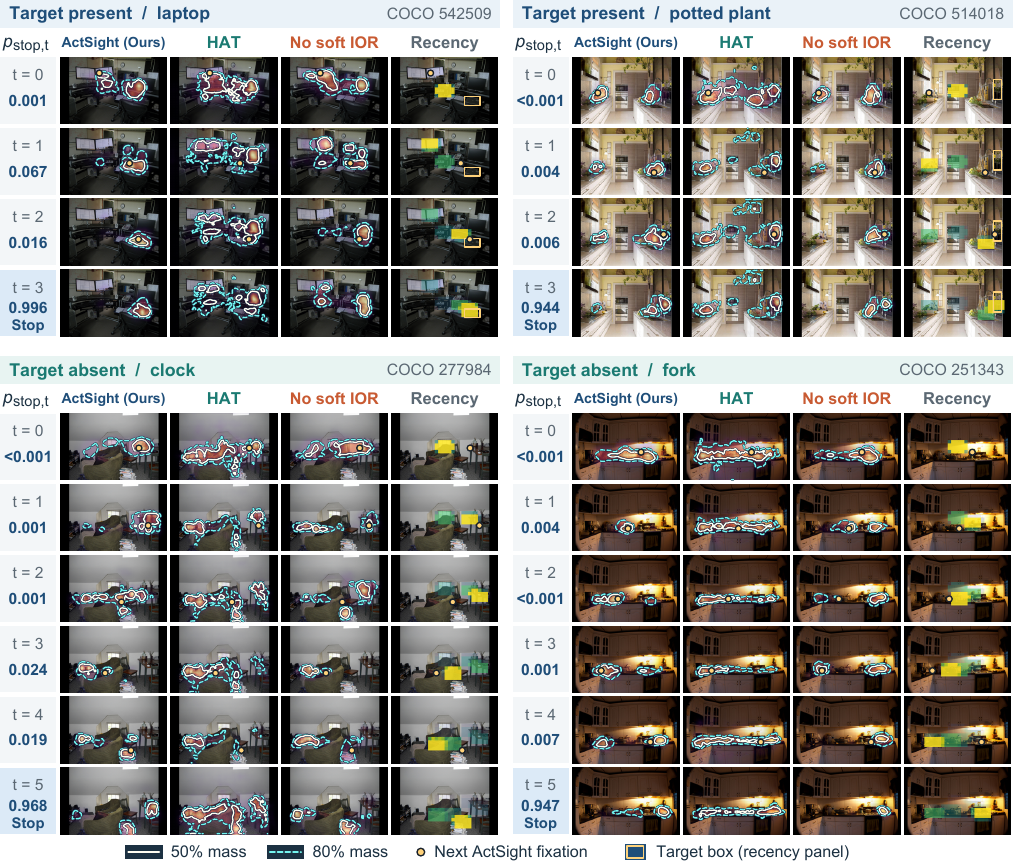}
\caption{\textbf{Complete conditional distribution evolution from initial center fixation to termination across four search cases.} Unrolled along the same $\temp=0.5$ sampled prefixes as \fref{search}, covering TP cases \emph{laptop} 542509 and \emph{potted plant} 514018 with terminal $\pstop=0.996$ and $0.944$, alongside TA cases \emph{clock} 277984 and \emph{fork} 251343 with terminal $\pstop=0.968$ and $0.947$. Column and contour conventions follow \fref{search}.}
\label{fig:cases}
\end{figure}

\clearpage
\begin{figure}[!t]
\centering
\includegraphics[width=\linewidth]{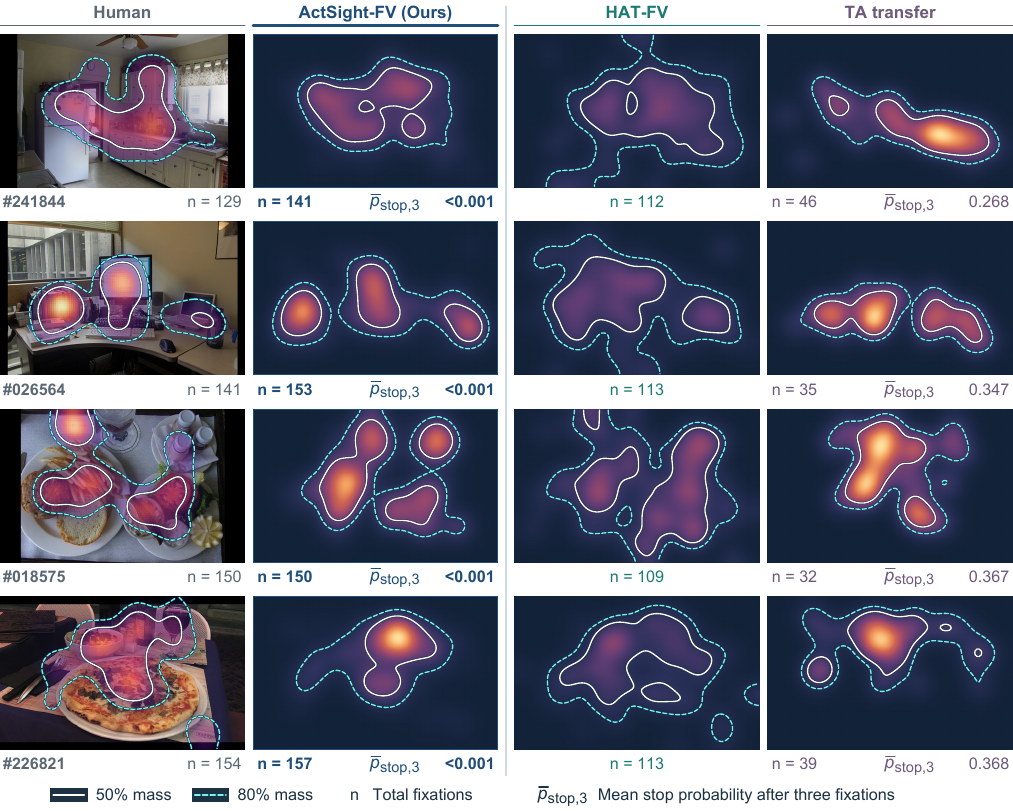}
\caption{\textbf{Closed-loop cumulative fixation densities across four free-viewing medoid scenes.} Scenes are cosine-distance medoids in DINOv3 feature space, pooling ten $\temp=1.0$ center-removed rollouts smoothed with a $\sigma=24$~px Gaussian. Conventions follow \fref{fv}, and model columns share peak color scaling within each row.}
\label{fig:medoids}
\end{figure}

\subsection{Cue-Free Exploration on Target-Absent Scenes}
To disentangle test-time cue removal from FV scanpath training, we take the rollout-selected TA policy and zero out its category residual and target similarity channel. We then sample 10 rollouts per image at $\temp=0.5$ under a 10-step budget across all 542 TA test images, yielding 5,420 trajectories with a mean length of 4.61 steps and 3,415 revisits across 19,575 eligible fixations. Let $\mathcal A_t$ denote rollouts still active immediately before the stopping decision at step $t$; the mean spatial forecast and mean stop probability are
\begin{equation}
\label{eq:explore}
\bar P_t(j)=\frac{1}{|\mathcal A_t|}\sum_{k\in\mathcal A_t} P_{kt}(j),\qquad
\bar p_{\mathrm{stop},t}=\frac{1}{|\mathcal A_t|}\sum_{k\in\mathcal A_t} p_{\mathrm{stop},t}^{(k)}.
\end{equation}

\begin{figure}[!ht]
\centering
\includegraphics[width=\linewidth]{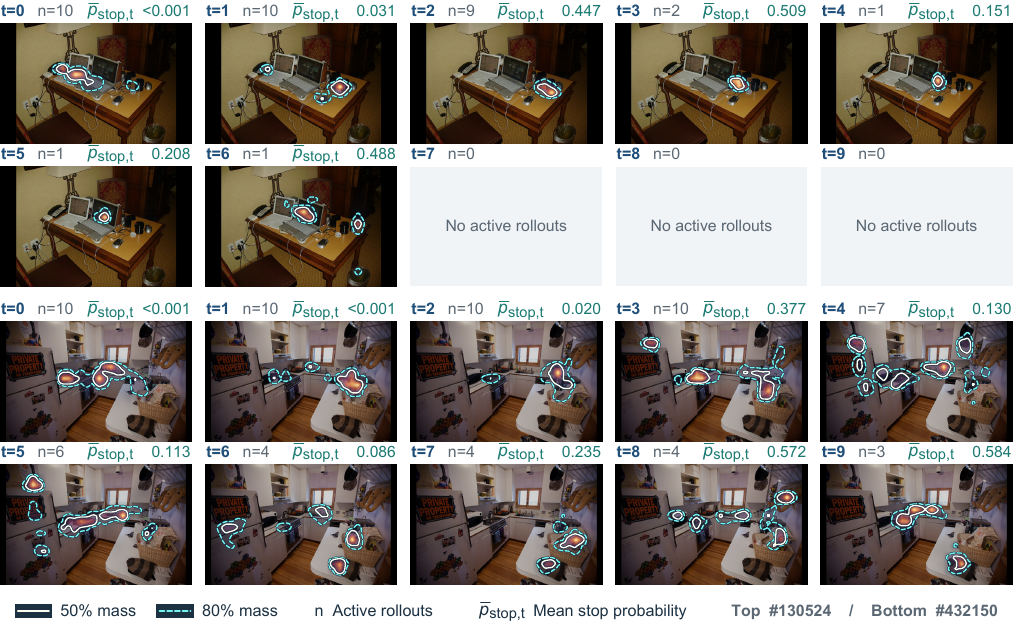}
\caption{\textbf{Step-wise mean spatial forecasts on target-absent scenes after removing the category cue.} Mean spatial distributions and stop probabilities computed by Eq.~\eqref{eq:explore} across active rollouts on TA scenes 130524 and 432150; blank panels indicate that all rollouts have terminated, and solid/dashed contours enclose 50\% and 80\% probability mass.}
\label{fig:explore}
\end{figure}

\clearpage
\section{Foveal Observation Misalignment Intervention}
\label{app:misalignment}

\subsection{Intervention Design and Statistical Protocol}
To test whether fixed, already-trained ActSight policies rely at inference on spatial alignment between each landing position $f_t$ and the resulting foveal observation $S_t$, we perform a controlled inference-time intervention on the six primary DINOv3 checkpoints: epoch 4 on TP and epoch 6 on TA and FV for one-step prediction, and epoch 25 across all three tasks for closed-loop generation. For all autonomous steps $t\geq 1$, we replace the aligned observation $S_t=\Phi_{\mathrm{vis}}(\mathrm{Crop}(I,f_t))$ with features $S'_t=\Phi_{\mathrm{vis}}(\mathrm{Crop}(I,g_t))$ cropped at a displaced location $g_t=f_t+\delta_t$, while keeping action tokens $E(a_t)$, in-place write-back coordinates, soft IOR updates, positional encodings, peripheral features $M_{-1}$, and residual intent $q$ anchored at the realized fixation $f_t$ (\fref{fm_mech}). The initial center observation at $f_0=(0.5,0.5)$ remains aligned with $\delta_0=0$.

\begin{figure}[!ht]
\centering
\includegraphics[width=\linewidth]{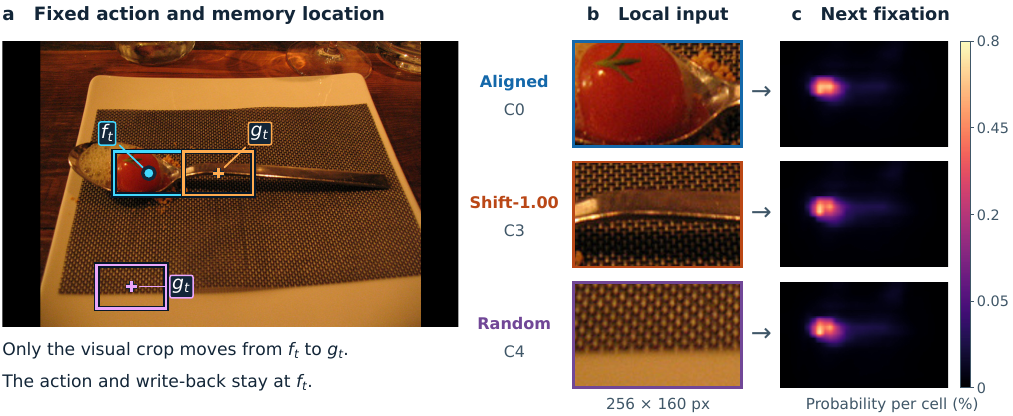}
\caption{\textbf{Foveal observation misalignment mechanism.} Illustrated on a single free-viewing step, the action token and in-place memory write-back remain anchored at the cyan-marked realized fixation $f_t$, whereas only the $256\times 160$~px foveal crop shifts to $g_t$ via full-window cardinal translation C3 or disjoint random placement C4 within the same image, directly altering the next-fixation density forecast on the $80\times 128$ grid under an identical history prefix.}
\label{fig:fm_mech}
\end{figure}

\textbf{Boundary-preserving translation and five intervention arms.}
Whenever a $256\times 160$ crop around $f_t$ crosses the $1680\times 1050$ image border, we preserve the exact ImageNet-mean padding layout and $5\times 8$ validity mask $\mathcal V_t$ of the aligned crop and translate only its in-bounds pixel region to a valid area of the same image so that valid pixel coverage remains identical. We compare five conditions: \textbf{C0} is the aligned baseline with $\delta_t=(0,0)$; \textbf{C1}, \textbf{C2}, and \textbf{C3}, denoted \emph{Shift-0.25}, \emph{Shift-0.50}, and \emph{Shift-1.00}, translate the crop by $0.25$, $0.50$, and $1.00$ window widths---$(\pm 64,0)$ or $(0,\pm 40)$, $(\pm 128,0)$ or $(0,\pm 80)$, and $(\pm 256,0)$ or $(0,\pm 160)$~px---sharing one uniformly sampled feasible cardinal direction per step; and \textbf{C4}, denoted \emph{Random}, samples uniformly from disjoint valid regions as an unstructured control excluded from linear dose-slope fits. Building on these arms, \textbf{Experiment~A} evaluates one-step predictions at $t\geq 1$ on aligned human prefixes across 5,379 TP, 20,780 TA, and 80,563 FV spatial transitions and 10,932, 25,842, and 86,453 stopping decisions, whereas \textbf{Experiment~B} unrolls closed-loop trajectories from aligned $f_0$ under synchronized random streams per task, rollout, and step so that the first autonomous landing $f_1$ matches identically across all 38,367 paired groups. For $\Delta=\mathrm{C3}-\mathrm{C0}$, we estimate 95\% confidence intervals via 10,000-replicate image-cluster paired bootstrap and apply Holm--Bonferroni correction within the 3 Experiment~A tests, within the 6 Experiment~B tests, and jointly across all 9 prespecified primary tests (\tref{fm_primary}).

\begin{table}[!ht]
\caption{\textbf{Nine prespecified primary tests comparing full-window translation C3 against the aligned baseline C0.} Differences equal $\mathrm{C3}-\mathrm{C0}$ alongside 95\% image-cluster paired bootstrap CIs from 10,000 replicates, with cIG in bit/fix and rate changes in pp. \emph{Family Holm} adjusts within the 3 Experiment~A or 6 Experiment~B tests, and \emph{Joint Holm} adjusts across all 9 tests.}
\label{tab:fm_primary}
\centering\footnotesize
\begin{fitTable}{9}{llllrrrrr}
\toprule
Exp. & Task & Decode & Metric & C0 & C3 & $\Delta$ [95\% CI] & Family Holm & Joint Holm\\
\midrule
A & TP & One step & cIG & 3.1294 & 3.0696 & $-0.0598\;[-0.0716,-0.0481]$ & 0.0006 & 0.0018\\
A & TA & One step & cIG & 1.7743 & 1.7005 & $-0.0738\;[-0.0815,-0.0659]$ & 0.0006 & 0.0018\\
A & FV & One step & cIG & 1.7069 & 1.6354 & $-0.0715\;[-0.0763,-0.0667]$ & 0.0006 & 0.0018\\
\midrule
B & TP & $\temp=1.0$ & SS & 0.4895 & 0.4761 & $-0.0133\;[-0.0178,-0.0088]$ & 0.0012 & 0.0018\\
B & TP & $\temp=0.5$ & Hit@6 (pp) & 82.78\% & 83.15\% & $+0.38\;[-0.57,+1.33]$ & 0.4498 & 0.4498\\
B & TA & $\temp=1.0$ & SS & 0.2171 & 0.2142 & $-0.0030\;[-0.0053,-0.0006]$ & 0.0220 & 0.0220\\
B & TA & $\temp=0.5$ & Reach@10 (pp) & 8.87\% & 7.27\% & $-1.60\;[-2.56,-0.64]$ & 0.0024 & 0.0024\\
B & FV & $\temp=1.0$ & SS & 0.2566 & 0.2513 & $-0.0053\;[-0.0070,-0.0036]$ & 0.0012 & 0.0018\\
B & FV & $\temp=1.0$ & Revisit (pp) & 38.71\% & 37.82\% & $-0.90\;[-1.49,-0.29]$ & 0.0108 & 0.0108\\
\bottomrule
\end{fitTable}
\end{table}

\subsection{One-Step Diagnostics, Closed-Loop Behavior, and Seed Robustness}
\tref{fm_onestep} details Experiment~A spatial prediction and stopping diagnostics across C0--C4. For steps $t\geq 1$, one-step cIG decreases monotonically from C0 to C3 across all three tasks, with linear slopes of $-0.0603$, $-0.0743$, and $-0.0732$~bit/fix per window width on TP, TA, and FV, and drops further under disjoint random crops C4 by $0.1088$, $0.1343$, and $0.1155$~bit/fix. Meanwhile, the mean stopping probability $p_{\mathrm{end}}$ at human termination steps diverges sharply by task: on TP, where stopping depends on target confirmation, $p_{\mathrm{end}}$ falls from $91.07\%$ to $85.86\%$ at C3, a drop of $5.21$~pp with 95\% CI $[-5.89,-4.58]$, whereas on target-free TA and FV it remains essentially invariant at $-0.07$~pp and $-0.00$~pp, with 95\% CIs $[-0.19,+0.03]$ and $[-0.08,+0.08]$.

\tref{fm_closed} and \fref{fm_closed} further summarize Experiment~B closed-loop behavior. On TP at $\temp=0.5$, full-window translation C3 converts 257 hits into misses and 280 misses into hits while leaving 5,583 outcomes unchanged (\fref{fm_qual}), yielding negligible shifts of $+0.38$~pp in overall Hit@6 and $+1.04$~pp in post-miss recovery after the first landing, with 95\% CI $[-1.59,+3.69]$. In contrast, immediate stopping upon hitting the target drops from $94.14\%$ to $83.77\%$, raising post-hit extra-saccade continuation from $5.86\%$ to $16.23\%$, an increase of $+10.37$~pp with 95\% CI $[+8.78,+11.99]$ that adds $+0.1403$ extra steps on average. Furthermore, on the 3,906 paired trajectories across 529 images that already hit the target on their shared first landing $f_1$, shifting only that step's foveal crop lowers mean predicted $\pstop$ by $10.63$~pp from $94.25\%$ to $83.62\%$, with 95\% CI $[-12.34,-8.98]$, and raises actual continuation by $10.52$~pp from $5.86\%$ to $16.39\%$, with 95\% CI $[+8.74,+12.29]$. On long-horizon tasks, C3 on TA at $\temp=0.5$ keeps mean length stable at $4.54$ versus $4.52$ steps while reducing budget truncations by $1.85$~pp from $4.44\%$ to $2.60\%$, lowering step-10 reach by $1.60$~pp; on FV at $\temp=1.0$, C3 reduces SS by $0.0053$, cumulative NSS by $0.0387$, and revisits by $0.90$~pp while leaving area coverage essentially unchanged at $-0.03$~pp. Finally, across three independent direction seeds under deterministic Mode decoding, C3 consistently lowers SS by $0.0137$, $0.0173$, and $0.0118$ on TP and by $0.0034$, $0.0029$, and $0.0025$ on TA, whereas on FV Mode it slightly raises SS by $+0.0068$, $+0.0058$, and $+0.0049$ by disrupting local greedy stagnation and lowering Mode revisits by $8.08$, $9.41$, and $7.70$~pp, echoing our Mode analysis in Section~\ref{sec:longhorizon}.

\begin{table}[!ht]
\caption{\textbf{Experiment~A one-step spatial prediction and stopping diagnostics across C0--C4.} Arms C0--C4 are evaluated at $t\geq 1$ on aligned human prefixes, while \emph{Full} includes $t=0$; $H$ denotes forecast entropy in bits, $p_{\mathrm{end}}$ denotes mean $\pstop$ at human termination steps, and \emph{Gate} denotes the mean write-back gate over covered cells.}
\label{tab:fm_onestep}
\centering\footnotesize
\begin{fitTable}{10}{llrrrrrrrr}
\toprule
Task & Arm & $n_{\mathrm{loc}}$ & cIG & cNSS & cAUC & $H$ & $\Delta$cIG [95\% CI] & $p_{\mathrm{end}}$ (\%) & Gate\\
\midrule
TP & Full & 11,384 & 2.7248 & 4.7297 & 0.9491 & 10.298 & --- & 91.07 & 0.4153\\
TP & C0 & 5,379 & 3.1294 & 5.3973 & 0.9501 & 10.111 & $+0.0000\;[+0.0000,+0.0000]$ & 91.07 & 0.4209\\
TP & C1 & 5,379 & 3.1133 & 5.3381 & 0.9500 & 10.127 & $-0.0161\;[-0.0214,-0.0108]$ & 89.86 & 0.4210\\
TP & C2 & 5,379 & 3.0916 & 5.2642 & 0.9499 & 10.151 & $-0.0378\;[-0.0463,-0.0296]$ & 87.83 & 0.4211\\
TP & C3 & 5,379 & 3.0696 & 5.2032 & 0.9497 & 10.188 & $-0.0598\;[-0.0716,-0.0481]$ & 85.86 & 0.4213\\
TP & C4 & 5,379 & 3.0205 & 5.1026 & 0.9487 & 10.231 & $-0.1088\;[-0.1232,-0.0942]$ & 85.16 & 0.4227\\
\midrule
TA & Full & 26,851 & 1.7364 & 2.9353 & 0.9129 & 11.188 & --- & 46.25 & 0.4419\\
TA & C0 & 20,780 & 1.7743 & 2.9356 & 0.9073 & 11.284 & $+0.0000\;[+0.0000,+0.0000]$ & 46.25 & 0.4456\\
TA & C1 & 20,780 & 1.7570 & 2.8965 & 0.9067 & 11.286 & $-0.0173\;[-0.0205,-0.0141]$ & 46.29 & 0.4456\\
TA & C2 & 20,780 & 1.7366 & 2.8560 & 0.9059 & 11.299 & $-0.0377\;[-0.0429,-0.0326]$ & 46.28 & 0.4459\\
TA & C3 & 20,780 & 1.7005 & 2.7911 & 0.9046 & 11.339 & $-0.0738\;[-0.0815,-0.0659]$ & 46.18 & 0.4470\\
TA & C4 & 20,780 & 1.6400 & 2.6945 & 0.9024 & 11.427 & $-0.1343\;[-0.1465,-0.1221]$ & 46.46 & 0.4493\\
\midrule
FV & Full & 86,564 & 1.6804 & 3.3807 & 0.9237 & 11.005 & --- & 40.52 & 0.3785\\
FV & C0 & 80,563 & 1.7069 & 3.3779 & 0.9226 & 11.016 & $+0.0000\;[+0.0000,+0.0000]$ & 40.52 & 0.3810\\
FV & C1 & 80,563 & 1.6932 & 3.3376 & 0.9222 & 11.016 & $-0.0137\;[-0.0154,-0.0120]$ & 40.48 & 0.3808\\
FV & C2 & 80,563 & 1.6685 & 3.2770 & 0.9215 & 11.027 & $-0.0384\;[-0.0413,-0.0355]$ & 40.47 & 0.3807\\
FV & C3 & 80,563 & 1.6354 & 3.2238 & 0.9204 & 11.062 & $-0.0715\;[-0.0763,-0.0667]$ & 40.51 & 0.3810\\
FV & C4 & 80,563 & 1.5914 & 3.1547 & 0.9187 & 11.105 & $-0.1155\;[-0.1227,-0.1083]$ & 40.57 & 0.3828\\
\bottomrule
\end{fitTable}
\end{table}

\begin{table}[!ht]
\caption{\textbf{Experiment~B closed-loop rollout metrics across C0--C4.} Mode rows use primary direction seed 0; the two behavioral percentage columns report Hit@6 and post-hit extra-saccade rate on TP, step-10 reach and revisit rate on TA, and area coverage and revisit rate on FV.}
\label{tab:fm_closed}
\centering\footnotesize
\begin{fitTable}{11}{ll*{9}{r}}
\toprule
&&\multicolumn{5}{c}{Sequence Score ($\sscore\uparrow$)}&\multicolumn{2}{c}{Steps}&\multicolumn{2}{c}{Key behavior (\%)}\\
\cmidrule(lr){3-7}\cmidrule(lr){8-9}\cmidrule(l){10-11}
Task & Decode & C0 & C1 & C2 & C3 & C4 & C0 & C3 & Metric 1 (C0 / C3) & Metric 2 (C0 / C3)\\
\midrule
TP & $\temp=1.0$ & 0.4895 & 0.4893 & 0.4842 & 0.4761 & 0.4694 & 1.76 & 1.88 & 77.94 / 78.17 & 7.36 / 17.02\\
TP & $\temp=0.5$ & 0.5330 & 0.5319 & 0.5258 & 0.5171 & 0.5137 & 1.47 & 1.62 & 82.78 / 83.15 & 5.86 / 16.23\\
TP & Mode & 0.5592 & 0.5600 & 0.5594 & 0.5455 & 0.5356 & 1.34 & 1.48 & 85.62 / 86.27 & 3.24 / 13.64\\
\midrule
TA & $\temp=1.0$ & 0.2171 & 0.2151 & 0.2148 & 0.2142 & 0.2120 & 4.47 & 4.49 & 6.98 / 6.26 & 15.23 / 13.76\\
TA & $\temp=0.5$ & 0.2283 & 0.2294 & 0.2278 & 0.2253 & 0.2253 & 4.52 & 4.54 & 8.87 / 7.27 & 19.22 / 16.27\\
TA & Mode & 0.2357 & 0.2377 & 0.2328 & 0.2323 & 0.2300 & 4.92 & 4.73 & 15.85 / 9.48 & 24.18 / 17.62\\
\midrule
FV & $\temp=1.0$ & 0.2566 & 0.2561 & 0.2549 & 0.2513 & 0.2494 & 14.65 & 14.45 & 11.92 / 11.88 & 38.71 / 37.82\\
FV & $\temp=0.5$ & 0.2644 & 0.2646 & 0.2644 & 0.2593 & 0.2569 & 15.08 & 14.80 & 10.62 / 10.81 & 50.28 / 47.84\\
FV & Mode & 0.2532 & 0.2604 & 0.2634 & 0.2601 & 0.2621 & 15.54 & 15.03 & 8.77 / 9.86 & 62.03 / 53.94\\
\bottomrule
\end{fitTable}
\end{table}

\clearpage
\begin{figure}[!t]
\centering
\includegraphics[width=\linewidth]{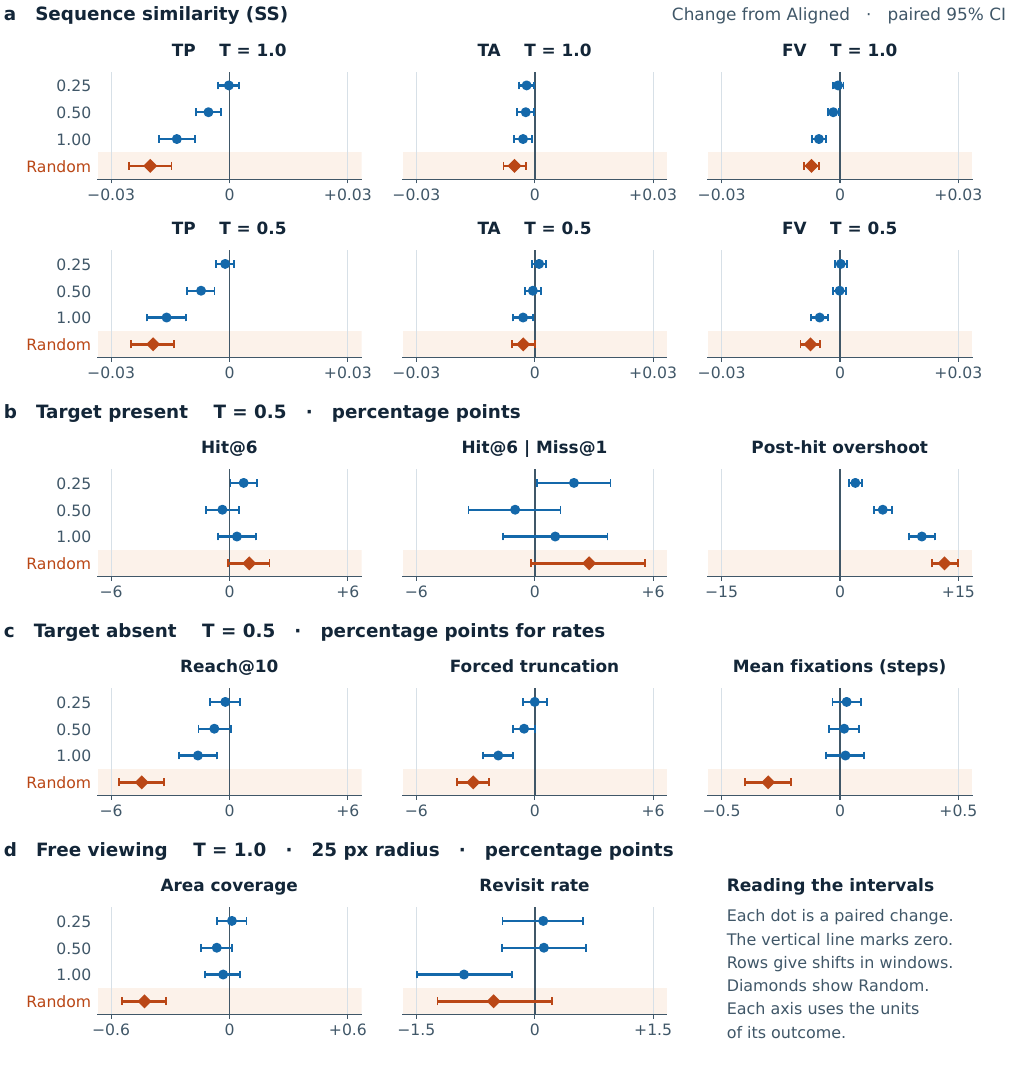}
\caption{\textbf{Closed-loop behavioral effects of foveal observation misalignment across tasks and shift magnitudes.} Points show paired differences relative to the aligned baseline C0 with 95\% image-cluster bootstrap CIs from 10,000 replicates across \textbf{(a)} TP, TA, and FV Sequence Score, \textbf{(b)} TP Hit@6 and post-hit extra-saccade rate at $\temp=0.5$, \textbf{(c)} TA step-10 reach, budget truncation, and mean steps at $\temp=0.5$, and \textbf{(d)} FV area coverage and revisit rate at $\temp=1.0$.}
\label{fig:fm_closed}
\end{figure}

\clearpage
\begin{figure}[!t]
\centering
\includegraphics[width=\linewidth]{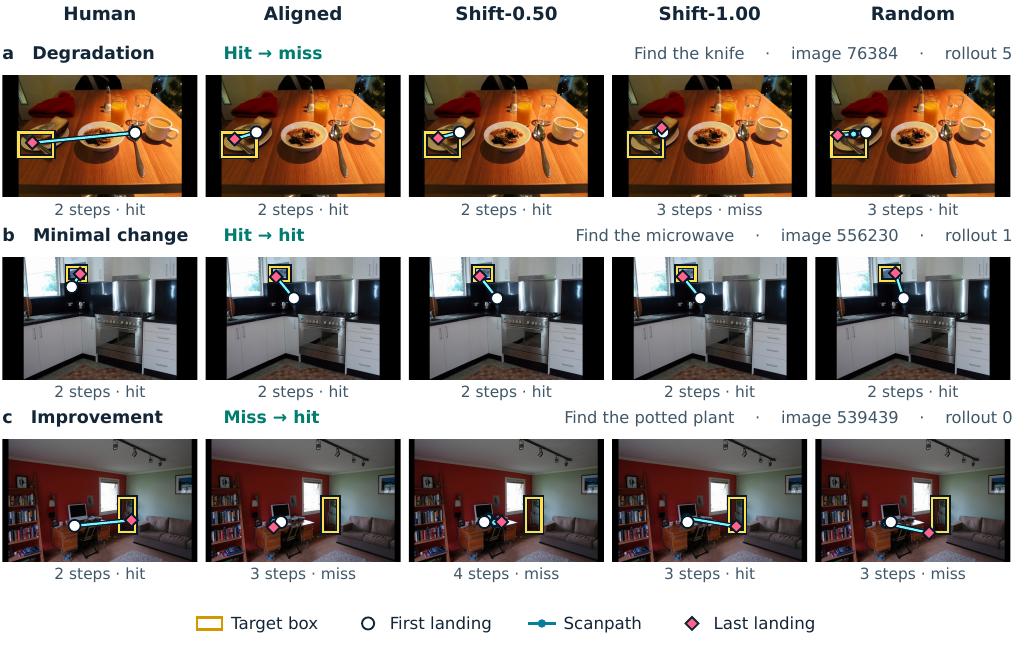}
\caption{\textbf{Paired target-present closed-loop trajectories at $\temp=0.5$ under foveal observation misalignment.} Fixing the image, target cue, and rollout draw while omitting the initial center $f_0$, representative pairs selected by outcome category and median trajectory discrepancy illustrate three outcomes of full-window translation C3 relative to aligned input C0: \textbf{(a)} hit-to-miss degradation, \textbf{(b)} minimal trajectory change, and \textbf{(c)} miss-to-hit recovery.}
\label{fig:fm_qual}
\end{figure}

\end{document}